\documentclass[11pt]{article}
\usepackage[letterpaper,margin=1in]{geometry}
\usepackage[T1]{fontenc}
\usepackage{times}
\usepackage{microtype}
\usepackage{amsthm}
\usepackage{graphicx}
\usepackage[round]{natbib}
\usepackage[colorlinks=true,linkcolor=blue,citecolor=blue,urlcolor=blue]{hyperref}
\theoremstyle{plain}
\newtheorem{theorem}{Theorem}[section]
\newtheorem{lemma}[theorem]{Lemma}
\newtheorem{proposition}[theorem]{Proposition}
\newtheorem{corollary}[theorem]{Corollary}
\theoremstyle{definition}
\newtheorem{definition}[theorem]{Definition}
\newtheorem{remark}[theorem]{Remark}

\newenvironment{keywords}{\par\medskip\noindent\textbf{Keywords:}~}{\par}
\usepackage{amsmath,amssymb}
\usepackage{booktabs}
\usepackage{algpseudocode}

\newcommand{\Z}{\mathbb{Z}}
\newcommand{\R}{\mathbb{R}}
\newcommand{\Fn}{\mathbb{F}_n}
\newcommand{\Fnx}{\mathbb{F}_n^\times}

\newcommand{\ee}[1]{\mathrm{e}^{2\pi i\,#1}}
\newcommand{\supp}{\operatorname{supp}}
\DeclareMathOperator{\Res}{Res}
\DeclareMathOperator{\corr}{corr}

\newcommand{\Lperp}{\Lambda^{\perp}}

\newcommand{\Hk}{\mathcal H^{\mathrm{Kor}}_{d,\alpha}}
\newcommand{\Hs}{\mathcal H_{d,\boldsymbol\gamma}}
\newenvironment{proofsketch}{\par\noindent\textbf{Proof sketch.}\ }{\hfill$\square$\par\medskip}
\newenvironment{proofof}[1]{\par\noindent\textbf{Proof of #1.}\ }{\hfill$\square$\par\medskip}

\title{Subgroup Rank-1 Lattices: Structured Quadrature with an
$O(n\log d)$ Feature Transform and Deterministic Guarantees in
Korobov and Sobolev Spaces}

\author{Yueming Lyu\\[2pt]
\small Centre for Frontier AI Research (CFAR)\\
\small Agency for Science, Technology and Research (A*STAR)\\
\small 1 Fusionopolis Way, \#16-16 Connexis, Singapore 138632\\
\small \texttt{yueminglyu@gmail.com}}
\date{\today}

\begin{document}

\maketitle

\begin{abstract}
Integrating a black-box function against the uniform measure on
$[0,1)^d$ is the core of random-feature kernel approximation,
kernel-mean estimation and linear-time attention, and the worst-case
error of an equal-weight rule over the unit ball of a reproducing
kernel Hilbert space (RKHS) is exactly the maximum mean discrepancy
(MMD) between the point set and the uniform distribution. When the $n$
points are also used as a design matrix $X\in\R^{n\times d}$ that is
passed through an elementwise nonlinearity $\Psi$ and then aggregated,
$\Psi(X)^\top v$, or expanded, $\Psi(X)w$, every standard quasi-Monte
Carlo point set costs $\Theta(nd)$ time and memory. We study
\emph{subgroup rank-1 lattices}: Korobov lattices whose generator
$(1,t,\dots,t^{d-1})$ uses a scalar $t\in\Fnx$ of fixed,
$n$-independent multiplicative order $m$. A coset decomposition of
$\Fnx$ computes both maps exactly, for arbitrary $\Psi$, in
$O(n\log m)$ time and $O(n)$ memory. The admissible generators form a
pool of fixed size $m-1$, so averaging arguments do not apply, and the
fast transform is incompatible with independent random shifts, so
guarantees must be deterministic. We obtain them by controlling the
Zaremba figure of merit $\varrho$ of the dual lattice through
resultants with the cyclotomic polynomial $\Phi_m$. (i) \emph{Uniform
rate.} For prime $m\ge d+1$, every admissible $t$ and every $n$,
$\varrho\ge n^{1/(m-1)}-d+1$, which gives squared worst-case error
$O(n^{-\alpha/(m-1)}(\log n)^{d-1})$ in the Korobov space of smoothness
$\alpha$. The exponent $\alpha/(m-1)$ is attained at every prime
$n=\Phi_m(a)$, so it is sharp if there are infinitely many such primes,
as Bunyakovsky's conjecture predicts, and for $m\le d$ the error never
decays.
(ii) \emph{Generic primes.} All but $O(N^{\theta}(\log N)^{d-1})$ of the
admissible primes in $[N,2N)$ have $\varrho\ge N^{\theta}$ for every
generator in the pool; for all but an $\varepsilon$-fraction the squared
error is $O_\varepsilon(n^{-\alpha}(\log n)^{(\alpha+1)d-1})$, the
optimal rate up to logarithms. (iii) \emph{Choice of $m$.} For
$m\le2d-1$ a search over the pool cannot improve the uniform exponent;
for every $m$, a comparison of Mahler measures across generators shows
that the best generator attains the exponent $\alpha/(3(d-1))$,
independent of $m$.
(iv) \emph{Non-periodic integrands.} In
weighted unanchored Sobolev spaces we prove that the shift-averaged,
the tent-transformed and the \emph{plain unshifted} rule of any rank-1
lattice have squared error $O(\varrho^{-2}(\log n)^{2d})$. For the
unshifted rule this follows from an exact Fourier decomposition and a
packing argument, and gives $O(n^{-2/(m-1)})$ uniformly, while keeping
the $O(n\log m)$ transform. Through the discrepancy of the point set,
all three rules have $e=O((\log n)^{d+1}/n)$ at generic primes for
every generator, one logarithm from the classical rate of good lattice
points, and unshifted rank-1 lattice rules attain $e=O((\log n)^d/n)$
at every prime. Numerical experiments are designed to test the
theorems: on 280
lattices $e^2\varrho^2$ stays bounded; at every admissible prime and
every generator for $(m,d)=(3,2),(5,3),(7,4)$, the exact unshifted
error follows $n^{-1/(m-1)}$ at the cyclotomic primes $n=\Phi_m(a)$
(fitted exponents $-0.51$, $-0.24$, $-0.16$) and $(\log n)^d/n$ elsewhere;
and the quantity averaged over the modulus has mean at most $1.4\%$ of
the proven bound, with $\mathcal R(n,t)\,n/(\log n)^d$ nearly constant
over $2\times10^3\le n\le4\times10^5$, which suggests that the extra
logarithm is an artifact of the proof.
\end{abstract}


\section{Introduction}
\label{sec:intro}

Many quantities in learning are integrals of a black-box function over a
high-dimensional cube: expectations under a generative model, kernel
mean embeddings, and shift-invariant or exponential kernels written as
expectations over random frequencies \citep{rahimi2007random}. The last
case now sits inside large language models, where linear-time attention
replaces $\exp(\mathbf x^\top\mathbf y)$ by an average over random
features \citep{choromanski2021rethinking}. An equal-weight rule
$Q_P(f)=\frac1n\sum_{\mathbf x\in P}f(\mathbf x)$ on a point set $P$
has worst-case error over the unit ball of an RKHS $\mathcal H_K$ equal
to the MMD between the empirical measure of $P$ and the uniform
distribution \citep{gretton2012kernel,dick2013high}, so choosing $P$ is
a problem of \emph{deterministic distribution compression}, and the
rate at which this MMD decays is the object of study. Rank-1 lattice
rules, $P=\{\{l\mathbf z/n\}\}_{l=0}^{n-1}$, are the simplest
constructions with near-optimal MMD decay in periodic (Korobov) and,
after shifting or folding, non-periodic (Sobolev) RKHSs
\citep{sloan2002component,kuo2003component,dick2013high}.

In learning, however, a point set is rarely used only to average
function values. Its points form a matrix $X\in\R^{n\times d}$ that is
passed through a scalar nonlinearity $\Psi$ applied entrywise, and then
combined with data: $Y=\Psi(X)^\top v$ (aggregation) or $u=\Psi(X)w$
(expansion). A quasi-Monte Carlo (QMC) feature map
\citep{avron2016quasi} and positive random features for attention
\citep{choromanski2021rethinking} have exactly this form. For Halton,
Sobol' or a generic lattice, both maps cost $\Theta(nd)$ time, $nd$
evaluations of $\Psi$, and $\Theta(nd)$ memory; at $d=2048$ and
$n\approx 4.1\times10^7$, $X$ alone has $8.4\times10^{10}$ entries.

\paragraph{This paper.} We fix the multiplicative order $m$ of the
Korobov parameter $t$ in $\mathbf z(t)=(1,t,\dots,t^{d-1})\bmod n$
independently of the prime $n$. The cosets of $H=\langle t\rangle$
turn both maps into short cyclic correlations, giving an exact
$O(n\log m)$-time, $O(n)$-memory algorithm for \emph{arbitrary} $\Psi$.
This structure raises two learning-theoretic questions that classical
lattice theory does not answer.
\begin{enumerate}
\item \emph{Does a fixed pool suffice?} Only $\varphi(m)$ generators are
admissible, a pool that does not grow with $n$, so the averaging
arguments that certify component-by-component (CBC) constructions are
unavailable. Convergence must be shown for \emph{every} admissible
$t$.
\item \emph{Can we avoid random shifts?} For non-periodic integrands, the
standard guarantees use a random shift $\boldsymbol\Delta\in[0,1)^d$
\citep{kuo2003component,dick2013high}. An independent shift per
coordinate destroys the cyclic structure that the fast transform relies
on (the map applied to column $j$ becomes $x\mapsto\Psi(\{x+\Delta_j\})$,
which depends on $j$). Guarantees that are useful together with the fast
transform must therefore be \emph{deterministic}.
\end{enumerate}

\paragraph{Contributions.}
\begin{enumerate}
\item \textbf{Fast elementwise transform} (\S\ref{sec:fast},
Proposition~\ref{prop:fast}). $\Psi(X)^\top v$ and $\Psi(X)w$ are
computed exactly in $O(n\log m)$ operations, $n$ evaluations of $\Psi$
and $O(n)$ memory, without forming $X$. Any coordinate-independent
transform of the points, such as the tent map, is absorbed into $\Psi$.
\item \textbf{A sharp uniform rate} (\S\ref{sec:gap}). For prime
$m\ge d+1$, every $t$ of order $m$ and every prime $n\equiv1\pmod m$,
the Zaremba figure of merit of the dual lattice satisfies
$\varrho\ge n^{1/(m-1)}-d+1$ (Lemma~\ref{lem:gap}), hence the squared
worst-case error in the Korobov space is
$O(n^{-\alpha/(m-1)}(\log n)^{d-1})$ (Theorem~\ref{thm:korobov}). At
primes $n=\Phi_m(a)$ the error is at least $2n^{-\alpha/(m-1)}$, so the
exponent cannot be improved uniformly in $n$ if there are infinitely
many such primes (Bunyakovsky's conjecture), and for $m\le d$ the
error is at least $2$ for every $n$ (Proposition~\ref{prop:floor}).
\item \textbf{Near-optimal rate at generic primes}
(Theorem~\ref{thm:generic}). A counting argument on resultants shows
that only $O(B(\log B)^{d-1})$ admissible primes in $[N,2N)$ have
$\varrho<B$ for some generator in the pool. For all but an
$\varepsilon$-fraction of admissible primes, \emph{every} generator
attains $e^2=O_\varepsilon(n^{-\alpha}(\log n)^{(\alpha+1)d-1})$; an
average over the modulus gives the weighted form $O(n^{-1/\lambda})$ of
the CBC bounds for every $m\ge d+1$ (Theorem~\ref{thm:avg}), and
$((\log n)^{d+1}/n)^\alpha$ for every generator
(Theorem~\ref{thm:lograte}). Since
$\varrho$ is computable, bad primes can be detected and avoided.
\item \textbf{Choice of $m$ and the value of the pool}
(Theorem~\ref{thm:pool}). For $m\le2d-1$ all generators share their
two-dimensional projections and the uniform exponent is sharp even for
the best generator. For $m\ge2d+1$ some generator has every
two-dimensional projection with figure of merit about $n^{2/(m+1)}$, at
every prime, which nearly doubles the exponent for the two-term part of
the error. For every $m$ and every prime, some generator has figure of
merit at least $c_dn^{1/(3(d-1))}$ (Theorem~\ref{thm:heights}).
\item \textbf{Non-periodic integrands} (\S\ref{sec:sobolev},
Theorem~\ref{thm:sobolev}). For \emph{any} rank-1 lattice with figure of
merit $\varrho$, the shift-averaged, tent-transformed and plain unshifted
rules in the weighted unanchored Sobolev space all have squared error
$O(\varrho^{-2}(\log n)^{2d})$, and at least $c\,\varrho^{-2}$. The
unshifted bound rests on an exact finite-Fourier decomposition
(Lemma~\ref{lem:decomp}) and a packing argument on cosets of the dual
lattice. For subgroup lattices it yields $e=O(n^{-1/(m-1)})$ uniformly
and $e=O(n^{-1})$ at generic primes, up to logarithms, for two
deterministic rules that keep the fast transform. Through the
discrepancy of the point set (Theorem~\ref{thm:sobrate}), every rule
also attains $e=O((\log n)^{d+1}/n)$ at generic primes, for every
generator, one logarithm from the classical rate of good lattice points
(Corollary~\ref{cor:sobrate}), and unshifted rank-1 lattice rules
attain the classical $e=O((\log n)^d/n)$ for every prime $n$, compared with the
$O(n^{-1/4}\sqrt{\log n})$ existence result of \citet{goda2025note}
(whose constant, unlike ours, is dimension-independent).
\item \textbf{Numerical validation} (\S\ref{sec:experiments}).
Experiments designed for the theorems: $e^2\varrho^2$ is bounded on
280 lattices (Lemma~\ref{lem:fom}, Theorem~\ref{thm:sobolev}); the
exact unshifted error separates into the uniform rate
$n^{-1/(m-1)}$ at the primes $n=\Phi_m(a)$ (Theorem~\ref{thm:korobov},
Corollary~\ref{cor:sobolev}) and, elsewhere, a rate consistent with
$(\log n)^d/n$, within the proven $(\log n)^{d+1}/n$
(Corollary~\ref{cor:sobrate}); and the averaged quantity $\mathcal R$ stays
far below the bound of the modulus-averaging argument
(Theorem~\ref{thm:lograte}).
\end{enumerate}

\paragraph{What the rates do and do not say.} The uniform exponent
depends on $m\ge d+1$ and is weak, and it is attained at the sparse
family of primes $n=\Phi_m(a)$, which is infinite if Bunyakovsky's
conjecture holds. At generic primes the
subgroup lattice matches, up to logarithms, the optimal rates
$n^{-\alpha}$ (Korobov) and $n^{-2}$ (Sobolev, squared error) that CBC
certifies for a searched generating vector. The logarithmic factors
carry exponents proportional to $d$, so none of our bounds is
dimension-independent. Table~\ref{tab:summary} places the results among
existing guarantees.

\paragraph{Related work.} Lattice rules go back to
\citet{korobov1959approximate}; see
\citet{niederreiter1992random,sloanjoe1994lattice,dick2013high}.
CBC constructions \citep{sloan2002component,kuo2003component} and fast
CBC \citep{nuyens2006fast} choose $\mathbf z$ by averaging over pools
that grow with $n$; fast CBC uses circulant structure to accelerate the
\emph{search}, whereas we fix a structured generator and accelerate the
\emph{use} of the point set. Lattice FFTs for function reconstruction
\citep{kammerer2014high} transform along the point index, not along
orbits of $\langle t\rangle$. For non-periodic integrands, random
shifts \citep{kuo2003component}, the tent (baker's) transform
\citep{hickernell2002obtaining,dick2014nonperiodic,cools2016tent} and,
recently, unshifted rules \citep{kazashi2020worst,goda2025note,nuyens2018vertex}
have been analyzed, for generating vectors obtained by averaging over
$\{1,\dots,n-1\}^d$ or for $d=2$. Structured random features
\citep{le2013fastfood,yu2016orthogonal} reach $O(n\log d)$ via random
Hadamard products, and QMC features \citep{avron2016quasi} improve
accuracy at $\Theta(nd)$ cost; the connections between quadrature, MMD
and random features are surveyed by \citet{bach2017equivalence}.
\citet{lyu2020subgroup} used the subgroup structure with $m=2d$ to build
a small closed-form point set by maximizing pairwise toroidal distance;
the fast transform and all convergence results here are new. Extended related work is in Appendix~\ref{app:related}.

\begin{table}[t]
\centering
\caption{Guarantees for rank-1 lattice rules. ``Det.'' means the bound
holds without randomization; ``fast'' means the rule admits the
$O(n\log m)$ elementwise transform. Rates are for the worst-case error
$e$ (not squared), up to powers of $\log n$; $\delta>0$ is arbitrary.
``Uniform'' holds for every admissible $n$ and $t$; ``generic'' for all
but an $\varepsilon$-fraction of admissible primes and every $t$;
``sharp'' means attained at every prime $n=\Phi_m(a)$.}
\label{tab:summary}
\small
\begin{tabular}{@{}llllll@{}}
\toprule
Space & Rule / generator & Det. & Fast & Rate of $e$ & Reference\\
\midrule
Korobov $\alpha$ & CBC & yes & no & $n^{-\alpha/2+\delta}$ & \citet{kuo2003component}\\
Korobov $\alpha$ & subgroup, uniform & yes & yes & $n^{-\alpha/(2(m-1))}$ (sharp) & Thm.~\ref{thm:korobov}\\
Korobov $\alpha$ & subgroup, generic & yes & yes & $n^{-\alpha/2}$ & Thm.~\ref{thm:generic}\\
\midrule
Sobolev & CBC + random shift & no & no & $n^{-1+\delta}$ & \citet{kuo2003component}\\
Sobolev & CBC + tent & yes & no & $n^{-1+\delta}$ & \citet{dick2014nonperiodic}\\
Sobolev & unshifted, averaged $\mathbf z$ & yes & no & $n^{-1/4}$ & \citet{goda2025note}\\
Sobolev & subgroup, tent or unshifted, uniform & yes & yes & $n^{-1/(m-1)}$ (sharp) & Cor.~\ref{cor:sobolev}\\
Sobolev & subgroup, tent or unshifted, generic & yes & yes & $(\log n)^{d+1}/n$ & Cor.~\ref{cor:sobrate}(a)\\
Sobolev & unshifted, averaged $\mathbf z$, every $n$ & yes & no & $(\log n)^d/n$ & Cor.~\ref{cor:sobrate}(b)\\
\bottomrule
\end{tabular}
\end{table}

\section{Setting}
\label{sec:prelim}

Throughout, $n$ is prime, $\Fn=\Z/n\Z$, and $\Fnx$ is cyclic of order
$n-1$. For a point set $P=\{\mathbf x_0,\dots,\mathbf x_{n-1}\}\subset
[0,1)^d$ and an RKHS $\mathcal H_K$ of functions on $[0,1)^d$ with
$\int K(\mathbf x,\mathbf y)\,d\mathbf y$ well defined, the worst-case
error of $Q_P$ is
\begin{equation}
\begin{split}
e(P;\mathcal H_K):=\sup_{\|f\|_K\le1}\Big|Q_P(f)-\!\int_{[0,1)^d}\!\!f\Big|
&=\Big\|\tfrac1n\textstyle\sum_l K(\cdot,\mathbf x_l)-\int K(\cdot,\mathbf y)\,d\mathbf y\Big\|_K\\
&=\mathrm{MMD}_K\big(\tfrac1n\textstyle\sum_l\delta_{\mathbf x_l},\,\mathrm{Unif}[0,1)^d\big),
\end{split}
\label{eq:wce-mmd}
\end{equation}
by the reproducing property and Cauchy--Schwarz \citep[\S3]{dick2013high}.
Consequently every bound below is a bound on an MMD, and for any feature
map $\phi:[0,1)^d\times\mathcal X\to\R$ with
$g_{\mathbf x,\mathbf y}:=\phi(\cdot,\mathbf x)\phi(\cdot,\mathbf y)\in
\mathcal H_K$, the feature estimate of $k(\mathbf x,\mathbf y)=\int
g_{\mathbf x,\mathbf y}$ obeys $|Q_P(g_{\mathbf x,\mathbf y})-k(\mathbf
x,\mathbf y)|\le e(P;\mathcal H_K)\,\|g_{\mathbf x,\mathbf y}\|_K$,
uniformly over any set of pairs on which $\|g_{\mathbf x,\mathbf y}\|_K$
is bounded.

\paragraph{Korobov space.} For $\alpha>1$ and $r_\alpha(\mathbf
h):=\prod_j\max(1,|h_j|)^{-\alpha}$, $\Hk$ has kernel $\sum_{\mathbf
h\in\Z^d}r_\alpha(\mathbf h)\ee{\mathbf h\cdot(\mathbf x-\mathbf y)}$; it
contains periodic functions with dominating mixed smoothness.

\paragraph{Weighted unanchored Sobolev space.} For weights
$\boldsymbol\gamma=(\gamma_u)_{u\subseteq\{1:d\}}$, $\gamma_u\ge0$,
$\gamma_\emptyset=1$, $\Hs$ is the RKHS with kernel
\begin{equation}
K_{\boldsymbol\gamma}(\mathbf x,\mathbf y)=\sum_{u\subseteq\{1:d\}}
\gamma_u\prod_{j\in u}\eta(x_j,y_j),\qquad
\eta(x,y)=\tfrac12B_2(|x-y|)+B_1(x)B_1(y),
\label{eq:sobolev-kernel}
\end{equation}
with $B_1(x)=x-\frac12$ and $B_2(x)=x^2-x+\frac16$ \citep[\S4.3]{dick2013high}.
Its norm is $\|f\|^2=\sum_u\gamma_u^{-1}\int_{[0,1]^{|u|}}\big(\int
\partial^u f\,d\mathbf x_{-u}\big)^2d\mathbf x_u$: functions need
square-integrable first mixed derivatives but are \emph{not} periodic.
Since $\int_0^1\eta(x,y)\,dy=0$,
\begin{equation}
e^2(P;\Hs)=\sum_{\emptyset\ne u\subseteq\{1:d\}}\gamma_u\,E_u(P),\qquad
E_u(P):=\frac1{n^2}\sum_{i,l=0}^{n-1}\prod_{j\in u}\eta(x_{ij},x_{lj}).
\label{eq:sob-wce}
\end{equation}
We write $r(\mathbf h):=\prod_{j\in\supp\mathbf h}(2\pi^2h_j^2)^{-1}$ and use
the absolutely convergent expansion $B_2(\{x\})=\sum_{h\ne0}\ee{hx}/(2\pi^2h^2)$.

\paragraph{Rank-1 lattices and aliasing.} For $\mathbf z\in\Fn^d$ the
rank-1 lattice is $P(\mathbf z)=\{\{l\mathbf z/n\}:0\le l<n\}$ and its
dual is $\Lperp(\mathbf z)=\{\mathbf h\in\Z^d:\mathbf h\cdot\mathbf
z\equiv0\pmod n\}$. Since $\frac1n\sum_l\ee{l\mathbf h\cdot\mathbf
z/n}=\mathbf 1[\mathbf h\in\Lperp]$,
\begin{equation}
e^2(P(\mathbf z);\Hk)=\sum_{\mathbf 0\ne\mathbf h\in\Lperp(\mathbf z)}r_\alpha(\mathbf h).
\label{eq:aliasing}
\end{equation}

\paragraph{Subgroup rank-1 lattices.}
\begin{definition}[Subgroup rank-1 lattice]
\label{def:subgroup}
Let $m\mid n-1$ and let $t\in\Fnx$ have multiplicative order exactly
$m$. The subgroup rank-1 lattice is $P(\mathbf z(t))$ with $\mathbf
z(t)=(1,t,\dots,t^{d-1})\bmod n$, $d\le m-1$. The order $m$ is fixed as
$n\to\infty$ along primes $n\equiv1\pmod m$, so only the $\varphi(m)$
generators of the unique order-$m$ subgroup $H\le\Fnx$ are admissible.
\end{definition}

\begin{lemma}[Coset structure]
\label{lem:coset}
With $q:=(n-1)/m$, $\Fnx$ is the disjoint union of the $q$ cosets
$cH=\{c,ct,\dots,ct^{m-1}\}$, and multiplication by $t$ acts on each
coset as a cyclic shift of length $m$.
\end{lemma}

This is Lagrange's theorem plus the fact that $ct^k=c$ iff $m\mid k$.
Every nonzero lattice point $l=ct^k$ has coordinates
$x_{l,j}=\{ct^{k+j-1}/n\}$: a length-$d$ window of a single length-$m$
cyclic sequence. Both the fast transform and, through $\Phi_m$, the
convergence theory exploit this.

\section{An exact $O(n\log m)$ elementwise lattice transform}
\label{sec:fast}

Let $X\in\R^{n\times m}$, $X_{l,j}=\{lt^{j-1}/n\}$ (the first $d$
columns are the lattice), let $\Psi:\R\to\R$ be arbitrary, and write
$\Psi(X)$ entrywise.

\begin{proposition}[Fast transform]
\label{prop:fast}
For any $\Psi$, $v\in\R^n$ and $w\in\R^m$, both $Y=\Psi(X)^\top v$ and
$u=\Psi(X)w$ can be computed exactly with $O(n\log m)$ arithmetic
operations, $n$ evaluations of $\Psi$, and $O(n)$ memory; direct
evaluation costs $\Theta(nm)$ operations, $nm$ evaluations of $\Psi$ and
$\Theta(nm)$ memory. With $m=\Theta(d)$ the cost is $O(n\log d)$.
\end{proposition}

\begin{proofsketch}
Substituting $r=lt^{j-1}$ gives $Y_j=\Psi(0)v_0+\sum_{r\in\Fnx}
\Psi(r/n)\,v_{rt^{-(j-1)}}$. On a coset $\{c,ct^{-1},\dots,ct^{-(m-1)}\}$
set $a_i=\Psi(ct^{-i}/n)$, $b_i=v_{ct^{-i}}$; the coset's contribution
to $Y_j$ is $\sum_ia_ib_{(i+j-1)\bmod m}$, the cyclic correlation of
$a$ and $b$ at lag $j-1$, so all $m$ lags cost one length-$m$ FFT pair.
Summing over $q$ cosets gives $O(qm\log m)=O(n\log m)$. For $u$, the
entries indexed by one coset are the $m$ lags of the correlation of
$(\Psi(ct^k/n))_k$ with $w$. No property of $\Psi$ is used. Full proofs,
pseudocode (Algorithms 1 and 2), and a floating-point verification are
in Appendix~\ref{app:fast}.
\end{proofsketch}

\begin{remark}[Which randomizations and transforms stay fast]
\label{rem:fast-compatible}
Proposition~\ref{prop:fast} needs the \emph{same} scalar map on every
coordinate. It therefore covers the unshifted rule, the tent-transformed
rule ($\Psi\circ\varphi$ with $\varphi(x)=1-|2x-1|$), an inverse-CDF
map to a Gaussian, and a diagonal shift $(\delta,\dots,\delta)$, but not
an independent uniform shift $\boldsymbol\Delta\in[0,1)^d$. This is why
\S\ref{sec:sobolev} insists on deterministic guarantees.
\end{remark}

\section{The figure of merit of subgroup lattices and the Korobov space}
\label{sec:gap}

From now on $m$ is prime, $2\le d\le m-1$, $n\equiv1\pmod m$ is prime,
and $t$ is any of the $m-1$ elements of order $m$. Write
$\Phi_m(x)=1+x+\dots+x^{m-1}$, $P_{\mathbf h}(x)=\sum_{j=0}^{d-1}h_jx^j$
for $\mathbf h\in\Z^d$, and $R(\mathbf h):=\Res(P_{\mathbf h},\Phi_m)\in\Z$.
For $\mathbf h\in\Z^d$ let $\varpi(\mathbf h):=\prod_j\max(1,|h_j|)$, so
that $r_\alpha=\varpi^{-\alpha}$. The (Zaremba) \emph{figure of merit}
of a rank-1 lattice is
\[
\varrho(\mathbf z):=\min\{\varpi(\mathbf h):\mathbf 0\ne\mathbf h\in\Lperp(\mathbf z)\}
\in[1,n]
\]
\citep[\S5]{niederreiter1992random}; $\varrho\le n$ because
$n\mathbf e_1$ is dual. Dual vectors supported on a subset of
coordinates are dual vectors, so every coordinate projection of the
lattice has figure of merit at least $\varrho(\mathbf z)$. Let
$\ell_n:=1+\log_2n$.

\begin{lemma}[Error and figure of merit]
\label{lem:fom}
For every rank-1 lattice and $\alpha>1$, with
$c_{d,\alpha}:=2^{d\alpha}\big(1+\frac{2}{1-2^{1-\alpha}}\big)^d$,
\[
2\,\varrho(\mathbf z)^{-\alpha}\;\le\;e^2\big(P(\mathbf z);\Hk\big)\;\le\;
c_{d,\alpha}\,\ell_n^{\,d-1}\,\varrho(\mathbf z)^{-\alpha}.
\]
\end{lemma}

This is classical up to the constant \citep[Thm.~5.34]{niederreiter1992random}.
The lower bound keeps the two terms $\pm\mathbf h^\ast$ of
\eqref{eq:aliasing} that attain $\varrho$. For the upper bound, two
dual vectors in the same signed dyadic box
$\{2^{k_j}\le\sigma_jh_j<2^{k_j+1}\}$ differ by a dual vector with
$\varpi\le2^{\sum_jk_j}$, so a box of volume $V$ contains at most
$\max(1,2V/\varrho)$ dual vectors, and none if $2^dV\le\varrho$; summing
$\varpi^{-\alpha}$ over boxes gives the claim (Appendix~\ref{app:korobov}).
The error is thus governed by $\varrho$, and the problem reduces to
bounding $\varrho$ for the subgroup lattice.

\begin{lemma}[Cyclotomic resultant criterion]
\label{lem:resultant}
(a) $\Phi_m(t)\equiv0\pmod n$, and $\Phi_m$ splits over $\Fn$ into the
$m-1$ linear factors $x-t'$, $t'$ of order $m$.
(b) $R(\mathbf h)=\prod_{k=1}^{m-1}P_{\mathbf h}(\zeta^k)$ with
$\zeta=\ee{/m}$, and $R(\mathbf h)\neq0$ for $\mathbf h\ne\mathbf 0$.
(c) If $\mathbf h\cdot\mathbf z(t)\equiv0\pmod n$ then $n\mid R(\mathbf h)$.
\end{lemma}

\begin{proof}
(a) $(t-1)\Phi_m(t)=t^m-1\equiv0$ and $t\not\equiv1$; $x^m-1$ is
separable over $\Fn$ with $m$ roots since $m\mid n-1$. (b) $\Phi_m$ is
monic, so the resultant is the product of $P_{\mathbf h}$ over the roots
of $\Phi_m$; if a factor vanished, the minimal polynomial $\Phi_m$ of
$\zeta^k$ would divide $P_{\mathbf h}\ne0$, impossible as $\deg
P_{\mathbf h}\le d-1<m-1$. (c) Reducing the Sylvester determinant mod
$n$ and using (a), $\overline{R(\mathbf h)}=\prod_{t'}\overline
P_{\mathbf h}(t')$ contains the factor $\overline P_{\mathbf
h}(t)=\mathbf h\cdot\mathbf z(t)\equiv0$.
\end{proof}

\begin{lemma}[Figure of merit of a subgroup lattice]
\label{lem:gap}
For every prime $n\equiv1\pmod m$ and every $t$ of order $m$,
\[
\varrho(\mathbf z(t))\;\ge\;n^{1/(m-1)}-d+1 .
\]
\end{lemma}

\begin{proof}
Let $\mathbf h\ne\mathbf 0$ be dual. By Lemma~\ref{lem:resultant},
$R(\mathbf h)$ is a nonzero multiple of $n$, and
$|P_{\mathbf h}(\zeta^k)|\le\|\mathbf h\|_1$, so
$n\le|R(\mathbf h)|\le\|\mathbf h\|_1^{m-1}$. For positive integers
$a_1,\dots,a_k$, $\prod a_i\ge\sum a_i-(k-1)$, hence
$\varpi(\mathbf h)\ge\|\mathbf h\|_1-(d-1)$.
\end{proof}

\begin{theorem}[Sharp uniform rate in the Korobov space]
\label{thm:korobov}
Let $\alpha>1$. (a) If $n^{1/(m-1)}\ge2(d-1)$, then for every $t$ of
order $m$,
\[
e^2\big(P(\mathbf z(t));\Hk\big)\;\le\;2^{\alpha}c_{d,\alpha}\,
\ell_n^{\,d-1}\;n^{-\alpha/(m-1)} .
\]
(b) If $n=\Phi_m(a)$ is prime for an integer $a\ge2$, then $t=a$ has
order $m$ modulo $n$, $\varrho(\mathbf z(a))\le a<n^{1/(m-1)}$, and
$e^2(P(\mathbf z(a));\Hk)>2\,n^{-\alpha/(m-1)}$.
\end{theorem}

\begin{proof}
(a) Lemma~\ref{lem:gap} gives $\varrho\ge n^{1/(m-1)}/2$; apply
Lemma~\ref{lem:fom}. (b) $n\mid a^m-1$ and $1<a<n$, so $a$ has order
$m$. The vector $(a,-1,0,\dots,0)$ is dual since $a-t=0$, and
$\varpi=a$; $\Phi_m(a)>a^{m-1}$ gives $a<n^{1/(m-1)}$. Apply the lower
bound of Lemma~\ref{lem:fom}.
\end{proof}

Part (b) applies, for example, to $(m,n,a)=(3,13,3),(5,31,2),(5,2801,7)$,
and with $t=-a$ to primes $n=(a^m+1)/(a+1)$. At each of them the
exponent $\alpha/(m-1)$ is attained. Whether there are infinitely many
such primes is a case of Bunyakovsky's conjecture; if there are, no
bound $O(n^{-\beta})$ with $\beta>\alpha/(m-1)$ holds for every $t$ at
every admissible prime, and in this sense the exponent is sharp.

\begin{proposition}[Exact threshold]
\label{prop:floor}
Extend Definition~\ref{def:subgroup} to $d\ge m$. If $d\ge m$, then $e^2(P(\mathbf z(t));\Hk)\ge2$ for every prime
$n\equiv1\pmod m$ and every $t$ of order $m$.
\end{proposition}

\begin{proof}
The vectors $\pm(1,\dots,1,0,\dots,0)$ (the coefficients of $\Phi_m$,
padded) are dual for every $(n,t)$ by Lemma~\ref{lem:resultant}(a), and
each has $r_\alpha=1$.
\end{proof}

The primes in Theorem~\ref{thm:korobov}(b) are rare. A dual vector with
small $\varpi$ forces $n$ to divide one of few bounded integers, and
this can be counted.

\begin{theorem}[Generic primes]
\label{thm:generic}
Let $N\ge2d$ and $1\le B\le N-d+1$. The number of primes $n\in[N,2N)$,
$n\equiv1\pmod m$, for which \emph{some} $t$ of order $m$ has
$\varrho(\mathbf z(t))\le B$ is at most
\[
(m-1)\,3^d\,B\,(1+\ln B)^{d-1}.
\]
Consequently, for $\varepsilon\in(0,1]$ and
$B_N:=\varepsilon N/\big((m-1)^23^d(1+\ln N)^d\big)$, all but at most
$\varepsilon N/((m-1)(1+\ln N))$ of these primes satisfy, for
\emph{every} $t$ of order $m$,
\[
\varrho(\mathbf z(t))>B_N\qquad\text{and}\qquad
e^2\big(P(\mathbf z(t));\Hk\big)\le c_{d,\alpha}\,\ell_n^{\,d-1}
\Big(\frac{2(m-1)^23^d(1+\ln n)^d}{\varepsilon\,n}\Big)^{\alpha}.
\]
\end{theorem}

\begin{proof}
If $\varrho(\mathbf z(t))\le B$ there is $\mathbf h\ne\mathbf 0$ with
$\varpi(\mathbf h)\le B$ and $n\mid R(\mathbf h)\ne0$
(Lemma~\ref{lem:resultant}). Since $|R(\mathbf h)|\le\|\mathbf
h\|_1^{m-1}\le(B+d-1)^{m-1}\le N^{m-1}$, at most $m-1$ primes $n\ge N$
divide $R(\mathbf h)$. The number of positive integer $k$-tuples with
product at most $B$ is at most $B(1+\ln B)^{k-1}$, so the number of
$\mathbf h\ne\mathbf 0$ with $\varpi(\mathbf h)\le B$ is at most
$\sum_{k=1}^d\binom dk2^kB(1+\ln B)^{k-1}\le3^dB(1+\ln B)^{d-1}$. The
consequence follows from $B_N(1+\ln B_N)^{d-1}\le\varepsilon
N/((m-1)^23^d(1+\ln N))$, $n<2N$, and Lemma~\ref{lem:fom}.
\end{proof}

By the prime number theorem for arithmetic progressions there are
$(1+o(1))N/((m-1)\ln N)$ admissible primes in $[N,2N)$, so the
exceptional set is an asymptotic fraction at most $\varepsilon$, and
since $\varrho$ is computable a bad pair $(n,t)$ can be detected before
use. Averaging over the modulus $n$, instead of over generating vectors
as in the classical existence and CBC proofs, gives the same conclusion
in their form, with general weights (Theorem~\ref{thm:avg}), and the
rate $((\log n)^{d+1}/n)^\alpha$ (Theorem~\ref{thm:lograte}): for every
$\lambda\in(1/\alpha,1]$ and all but an $\varepsilon$-fraction of
admissible primes, the best generator has
$e^2\le((m-1)S_\lambda/(\varepsilon N))^{1/\lambda}(1+o(1))$ and every
generator has $e^2\le((m-1)^2S_\lambda/(\varepsilon N))^{1/\lambda}(1+o(1))$,
where $S_\lambda$ is bounded independently of $d$ for summable product
weights. The only assumption is $m\ge d+1$, which is necessary by
Proposition~\ref{prop:floor}, and the constants favour the smallest
such $m$. The rate fails at the primes $n=\Phi_m(a)$, where every
generator has $\varrho\le a^{\lfloor m/d\rfloor}$
(Proposition~\ref{prop:cap}). These results are in \S\ref{sec:avg}.

\subsection{Averaging over the modulus}
\label{sec:avg}

The classical existence and CBC bounds for lattice rules average the
squared error over generating vectors $\mathbf z\in\{1,\dots,n-1\}^d$.
A subgroup lattice has only $m-1$ generators, but one can average over
the \emph{modulus} $n$. For weights $\boldsymbol\gamma=(\gamma_u)$ let
$r_{\alpha,\boldsymbol\gamma}(\mathbf h):=\gamma_{\supp\mathbf h}\prod_{j\in\supp\mathbf h}|h_j|^{-\alpha}$
and let $e^2_{\alpha,\boldsymbol\gamma}(n,t):=\sum_{\mathbf 0\ne\mathbf
h\in\Lperp(\mathbf z(t))}r_{\alpha,\boldsymbol\gamma}(\mathbf h)$ be the
squared worst-case error in the weighted Korobov space
($\gamma_u\equiv1$ gives $\Hk$). For $\lambda\in(1/\alpha,1]$ put
\[
S_\lambda:=\sum_{\mathbf h\ne\mathbf 0}r_{\alpha,\boldsymbol\gamma}(\mathbf h)^\lambda\ln\|\mathbf h\|_1
\;\le\;\frac{\zeta_1(\alpha\lambda)}{\zeta(\alpha\lambda)}\sum_{u\ne\emptyset}\gamma_u^\lambda\,|u|\,\big(2\zeta(\alpha\lambda)\big)^{|u|},
\qquad\zeta_1(x):=\sum_{k\ge1}\frac{\ln(1+k)}{k^{x}} .
\]
The inequality uses $\ln\|\mathbf h\|_1\le\sum_{j\in\supp\mathbf
h}\ln(1+|h_j|)$. For product weights the right side is at most
$2\zeta_1(\alpha\lambda)\big(\sum_j\gamma_j^\lambda\big)\exp\big(2\zeta(\alpha\lambda)\sum_j\gamma_j^\lambda\big)$,
which is bounded independently of $d$ when
$\sum_j\gamma_j^\lambda<\infty$; the classical bounds have
$\sum_u\gamma_u^\lambda(2\zeta(\alpha\lambda))^{|u|}$ in its place
\citep[\S5]{dick2013high}.

\begin{theorem}[Averaging over the modulus]
\label{thm:avg}
Let $m$ be prime, $2\le d\le m-1$, $N\ge2$, and let $\mathcal P_N$ be the
set of primes $n\in[N,2N)$ with $n\equiv1\pmod m$, $\pi_N:=|\mathcal
P_N|\ge1$. For $n\in\mathcal P_N$ let $T_n$ be the $m-1$ elements of
order $m$ modulo $n$. Then for every $\lambda\in(1/\alpha,1]$:
\begin{enumerate}
\item[(a)] $\displaystyle\frac{1}{(m-1)\pi_N}\sum_{n\in\mathcal P_N}\sum_{t\in T_n}
e^2_{\alpha,\boldsymbol\gamma}(n,t)^{\lambda}\;\le\;\frac{S_\lambda}{\pi_N\ln N}$.
\item[(b)] For every $\varepsilon\in(0,1]$, all but at most
$\varepsilon\pi_N$ primes $n\in\mathcal P_N$ satisfy
\[
\min_{t\in T_n}e^2_{\alpha,\boldsymbol\gamma}(n,t)\le\Big(\frac{S_\lambda}{\varepsilon\,\pi_N\ln N}\Big)^{1/\lambda},
\qquad
\max_{t\in T_n}e^2_{\alpha,\boldsymbol\gamma}(n,t)\le\Big(\frac{(m-1)\,S_\lambda}{\varepsilon\,\pi_N\ln N}\Big)^{1/\lambda},
\]
each for its own exceptional set.
\end{enumerate}
By the prime number theorem for arithmetic progressions,
$\pi_N\ln N=(1+o(1))N/(m-1)$ for fixed $m$, so the two bounds in (b)
are $\big((m-1)S_\lambda/(\varepsilon N)\big)^{1/\lambda}$ and
$\big((m-1)^2S_\lambda/(\varepsilon N)\big)^{1/\lambda}$ up to $1+o(1)$,
that is, $O(n^{-1/\lambda})$ for every $\lambda>1/\alpha$.
\end{theorem}

\paragraph{The rate $((\log n)^{d+1}/n)^\alpha$.} Theorem~\ref{thm:generic}
gives $n^{-\alpha}(\log n)^{\alpha d+d-1}$, through the figure of merit.
Averaging over the modulus the classical quantity
\[
\mathcal R(n,t):=\sum_{\mathbf 0\ne\mathbf h\in C_n\cap\Lperp(\mathbf z(t))}r_1(\mathbf h),
\qquad C_n:=\{\mathbf h\in\Z^d:|h_j|<n/2\ \forall j\},
\]
for which $\varrho(\mathbf z(t))\ge1/\mathcal R(n,t)$
\citep[\S5]{niederreiter1992random}, gives instead
$n^{-\alpha}(\log n)^{\alpha(d+1)}$, which is smaller when $\alpha<d-1$,
and, more importantly, controls the discrepancy used in
\S\ref{sec:sobrate}.

\begin{theorem}[Logarithmic rate]
\label{thm:lograte}
In the setting of Theorem~\ref{thm:avg}, with unit weights and
$\alpha>1$:
\begin{enumerate}
\item[(a)] $\displaystyle\frac{1}{(m-1)\pi_N}\sum_{n\in\mathcal P_N}\sum_{t\in T_n}\mathcal R(n,t)
\;\le\;\Psi_N:=\frac{\ln(dN)\,(3+2\ln N)^d}{\pi_N\ln N}$.
\item[(b)] For every odd prime $n$ and every $\mathbf z$,\quad
$e^2\big(P(\mathbf z);\Hk\big)\le\big(1+2\zeta(\alpha)\big)^d\,\mathcal R^\alpha
+\big(1+2\zeta(\alpha)n^{-\alpha}\big)^d-1$.
\item[(c)] For every $\varepsilon\in(0,1]$, all but at most
$\varepsilon\pi_N$ primes $n\in\mathcal P_N$ satisfy
\[
\min_{t\in T_n}e^2\big(P(\mathbf z(t));\Hk\big)\le
\big(1+2\zeta(\alpha)\big)^d\Big(\frac{\Psi_N}{\varepsilon}\Big)^{\alpha}
+\big(1+2\zeta(\alpha)n^{-\alpha}\big)^d-1,
\]
and the same bound with $\varepsilon$ replaced by $\varepsilon/(m-1)$
holds for $\max_{t\in T_n}$. Since $\pi_N\ln N=(1+o(1))N/(m-1)$ and
$N\le n<2N$, we have $\Psi_N=(1+o(1))(m-1)(2\ln N)^d\ln N/N$, and both bounds are
\[
O\Big(\Big(\frac{(\log n)^{d+1}}{n}\Big)^{\alpha}\Big),
\]
with constants $\big(1+2\zeta(\alpha)\big)^d\big(2^{d+1}(m-1)/\varepsilon\big)^\alpha$
and $\big(1+2\zeta(\alpha)\big)^d\big(2^{d+1}(m-1)^2/\varepsilon\big)^\alpha$
up to $1+o(1)$.
\end{enumerate}
\end{theorem}

Theorem~\ref{thm:lograte} is one logarithm short of the rate
$((\log n)^d/n)^\alpha$ of the classical existence theorems for good
lattice points (the lower bound for lattice rules is of order
$(\log n)^{d-1}/n^\alpha$, \citealp[\S5]{niederreiter1992random}). The
extra logarithm is the density of primes. For a uniform generating
vector $\mathbf z\in\{1,\dots,n-1\}^d$, a fixed $\mathbf h\in C_n$ is
dual with probability at most $1/(n-1)$; over the about $N/\ln N$ pairs
$(n,t)$, the divisibility argument only shows that $\mathbf h$ is dual
for at most $(m-1)\ln\|\mathbf h\|_1/\ln N\approx m-1$ of them, a
fraction of order $(m-1)\ln N/N$. In the experiments of \S\ref{sec:experiments},
$\mathcal R\,n/(\ln n)^d$ does not grow with $n$, so the true behaviour
appears to be $(\log n)^d/n$; closing this gap would need an
equidistribution statement for the values $P_{\mathbf h}(t)$ modulo $n$
on average over $\mathbf h$. The proofs of Theorems~\ref{thm:avg}
and~\ref{thm:lograte} are in Appendix~\ref{app:match}.

\paragraph{Which assumption on $m$ is needed.} The proofs use
$m$ only through $R(\mathbf h)\ne0$, that is, through $d\le m-1$. By
Proposition~\ref{prop:floor} this is also necessary. So the weighted rate
$O(n^{-1/\lambda})$ of the classical constructions is matched, at all
but an $\varepsilon$-fraction of admissible primes, for every prime
$m\ge d+1$, and the constants
$(m-1)^{1/\lambda}$ and $(m-1)^{2/\lambda}$ favour the smallest such
$m$. Since there is a prime in $[d+1,2d+1]$, the dependence on the
dimension beyond $S_\lambda$ is polynomial, $O(d^{1/\lambda})$ for the
best generator; the classical bounds have no such factor. The search
over the pool is worth exactly one factor $(m-1)^{1/\lambda}$ in these
bounds. For $m=d+1$ the pool is degenerate
(Theorem~\ref{thm:pool}(a)) and the two bounds describe the same
lattice, so the first one applies to every generator.

\begin{proposition}[Obstruction at cyclotomic primes]
\label{prop:cap}
If $n=\Phi_m(a)$ is prime, then every generator $t$ of order $m$ has
$\varrho(\mathbf z(t))\le a^{\lfloor m/d\rfloor}$, hence
$e^2(P(\mathbf z(t));\Hk)\ge2\,n^{-\alpha\lfloor m/d\rfloor/(m-1)}$.
\end{proposition}

\begin{proof}
Let $t=a^c$. The $d$ residues $0,c,\dots,(d-1)c$ are distinct points of
the cycle $\Z_m$, so two of them are at cyclic distance
$k\le\lfloor m/d\rfloor$: $\delta c\equiv\pm k\pmod m$ for some
$1\le\delta\le d-1$ and $k\ge1$. Then $t^\delta\equiv a^{\pm k}$, so
$a^k\mathbf e_i-\mathbf e_{i+\delta}$ or $\mathbf e_i-a^k\mathbf
e_{i+\delta}$ is a dual vector, with $\varpi=a^k$; and $a<n^{1/(m-1)}$.
\end{proof}

Together with Theorem~\ref{thm:rr}, at these primes the best generator
has $a^{\lfloor(m-1)/d\rfloor}-d+1\le\varrho\le a^{\lfloor m/d\rfloor}$,
of order $n^{1/d}$ at best, so no choice of $m$ and no search over the
pool gives $n^{-\alpha+\delta}$ at these primes. If there are
infinitely many of them, as Bunyakovsky's conjecture predicts, no rate
faster than $n^{-\alpha\lfloor m/d\rfloor/(m-1)}$ holds at every
admissible prime. What is proved is the rate at almost every prime, and $\varrho$ or the error
itself certifies a given pair $(n,t)$ in $O(nd)$ operations.

\subsection{Choosing $m$: when can searching the pool help?}
\label{sec:pool}

The uniform exponent $\alpha/(m-1)$ favours small $m$, yet in practice
$m\approx2d$ with a search over the pool works better than
$m\approx d$. The explanation is the structure of the pool, and the
threshold is $m\ge2d+1$. Let $g(s):=\varrho\big((1,t^s)\big)$ for
$s\in\Z_m\setminus\{0\}$ be the figure of merit of the two-dimensional
lattice with generator $(1,t^s)$; $g(s)=g(-s)$. The projection of
$P(\mathbf z(t^c))$ on coordinates $i<j$ is the lattice $(1,t^{c(j-i)})$,
so
\[
\varrho(\mathbf z(t^c))\;\le\;\varrho_2(t^c):=\min_{1\le\delta\le d-1}g(c\,\delta),
\]
and $\varrho_2$ governs all dual vectors with at most two nonzero
entries.

\begin{theorem}[Pool structure]
\label{thm:pool}
Let $m$ be prime, $2\le d\le m-1$, $n\equiv1\pmod m$ prime, $t$ of order $m$.
\begin{enumerate}
\item[(a)] If $d=m-1$, the point sets $P(\mathbf z(t^c))$,
$c=1,\dots,m-1$, are coordinate permutations of one another.
\item[(b)] If $m\le2d-1$, then $\varrho_2(t^c)=\min_{s\ne0}g(s)$ for
every $c$. In particular, if $n=\Phi_m(a)$ is prime, \emph{every}
generator in the pool has $\varrho\le a<n^{1/(m-1)}$ and
$e^2>2n^{-\alpha/(m-1)}$.
\item[(c)] (Power dichotomy.) For $s\ne0$ and $k\ge1$ with
$ks\not\equiv0$: either $g(ks)=g(s)^k$, or $g(s)^k\,(g(ks)+1)\ge n$.
\item[(d)] If $m\ge2d+1$, then for every admissible prime $n$ some
generator $t^c$ has
$\varrho_2(t^c)\ge\varrho_2^\ast:=\min\big((n^{1/(m-1)}-1)^2,\;n^{2/(m+1)}-1\big)$.
\item[(e)] All dual vectors of $\mathbf z(t)$ with
$\|\mathbf h\|_1<n^{1/(2(d-1))}$ are polynomial multiples of a single
irreducible $f_t\in\Z[x]$ with $f_t(t)\equiv0\pmod n$. By
Lemma~\ref{lem:gap} such vectors can exist only if $m\ge2d+1$.
\end{enumerate}
\end{theorem}

Proofs are in Appendix~\ref{app:pool}. Parts (a) and (b) say that for
$m\le2d-1$ all generators share their two-dimensional projections (and
for $d=m-1$ everything), so a search cannot remove a bad pair of
coordinates and the exponent $\alpha/(m-1)$ is attained at the primes
$n=\Phi_m(a)$ even by the best generator; this includes $m=2d-1$. For $m\ge2d+1$ the pool is
genuinely diverse. By (d), with $\ell_n$ and $c_{2,\alpha}$ as in
Lemma~\ref{lem:fom}, the best generator satisfies
\begin{equation}
\sum_{\mathbf 0\ne\mathbf h\in\Lperp,\ |\supp\mathbf h|\le2}r_\alpha(\mathbf h)
\le2d\,\zeta(\alpha)\,n^{-\alpha}+\tbinom d2c_{2,\alpha}\,\ell_n\,(\varrho_2^\ast)^{-\alpha}
=O\big(n^{-2\alpha/(m+1)}\log n\big)
\label{eq:order2}
\end{equation}
for \emph{every} admissible prime, against the sharp
$n^{-\alpha/(m-1)}$ for the worst generator: the exponent nearly
doubles. The same holds in $\Hs$ with weights of order two
($\gamma_u=0$ for $|u|\ge3$), where all three rules satisfy
$e^2=O(n^{-4/(m+1)}(\log n)^4)$ (Corollary~\ref{cor:order2}). Two further techniques control the \emph{full} figure of merit of the
best generator (Appendix~\ref{app:techniques}). Writing
$t^s\equiv-x/y\pmod n$ with $|xy|=g(s)$ and evaluating dual polynomials
at this rational number gives
$\varrho(\mathbf z(t^{ks}))\ge\min(g(s)^k,\,n\,g(s)^{-k(d-1)}-d+1)$
(Theorem~\ref{thm:rr}); at $n=\Phi_m(a)$ the best generator then has
$\varrho\ge a^{\lfloor(m-1)/d\rfloor}-d+1$, against $a$ for the worst.
Comparing Mahler measures across the generators $t^s$ and $t^{2s}$
shows that, for every admissible prime and \emph{every} $m$, some
generator has all dual vectors of $\ell_1$-norm at least
$(n2^{-(d-1)^2})^{1/(3(d-1))}$ (Theorem~\ref{thm:heights}), so the best
generator has $e^2=O(n^{-\alpha/(3(d-1))}(\log n)^{d-1})$, independently of
$m$; a refinement shows that the pool defeats an obstruction of degree
$e$ exactly when $m\ge2d+e$ (Corollary~\ref{cor:square}). Euclidean packing gives the optimal order
$n^{-2s/d}$ in isotropic Sobolev spaces when $d=m-1$
(Theorem~\ref{thm:iso}). Finally, a search also helps at generic primes,
for every $m$: the number of admissible primes in $[N,2N)$ at which
\emph{all} generators have $\varrho\le B$ is at most
$3^dB(1+\ln B)^{d-1}$, a factor $m-1$ fewer than in
Theorem~\ref{thm:generic} (Theorem~\ref{thm:bestgeneric}).

\section{Non-periodic integrands: weighted unanchored Sobolev spaces}
\label{sec:sobolev}

Learning integrands are rarely periodic, and functions in $\Hs$ may
take different values on opposite faces of the cube. We analyze three
ways to apply a rank-1 lattice $P=P(\mathbf z)$, $\mathbf
x_l=\{l\mathbf z/n\}$, to $f\in\Hs$:
\[
Q^{\mathrm{sh}}_{\boldsymbol\Delta}(f)=\tfrac1n{\textstyle\sum_l}f(\{\mathbf
x_l+\boldsymbol\Delta\}),\qquad
Q^{\varphi}(f)=\tfrac1n{\textstyle\sum_l}f(\varphi(\mathbf x_l)),\qquad
Q(f)=\tfrac1n{\textstyle\sum_l}f(\mathbf x_l),
\]
the randomly shifted, the tent-transformed ($\varphi(x)=1-|2x-1|$
coordinatewise), and the unshifted rule. The last two are deterministic
and fast (Remark~\ref{rem:fast-compatible}).

\begin{lemma}[Fourier forms]
\label{lem:sob-forms}
For any $\mathbf z$ with $P=P(\mathbf z)$ and $\Lperp=\Lperp(\mathbf z)$:
\begin{enumerate}
\item[(i)] $\displaystyle e^{\mathrm{sh}}(P)^2:=\int_{[0,1)^d}e^2(\{P+\boldsymbol\Delta\};\Hs)\,d\boldsymbol\Delta=
\sum_{\mathbf 0\ne\mathbf h\in\Lperp}\gamma_{\supp\mathbf h}\,r(\mathbf h)$;
\item[(ii)] $\displaystyle e^2(\varphi(P);\Hs)=\sum_{\mathbf 0\ne\mathbf h\in\Lperp}
\gamma_{\supp\mathbf h}\,r(\mathbf h)\,N(\mathbf h)$, with
$N(\mathbf h):=\#\{\boldsymbol\sigma\in\{\pm1\}^{\supp\mathbf h}:\boldsymbol\sigma\odot\mathbf h\in\Lperp\}\in[2,2^{|\supp\mathbf h|}]$.
\end{enumerate}
\end{lemma}

\begin{proof}
(i) is \citet[Lemma~5.5]{dick2013high} with the shift-invariant kernel
$\sum_u\gamma_u\prod_{j\in u}B_2(\{x_j-y_j\})$, expanded in Fourier
series. (ii) One checks
$\eta(x,y)=\sum_{k\ge1}2\cos(\pi kx)\cos(\pi ky)/(\pi^2k^2)$
(Appendix~\ref{app:unshifted}). Since
$\cos(\pi k\varphi(x))=\cos(2\pi kx)$,
$\eta(\varphi(x),\varphi(y))=\sum_{h\ne0}(2\pi^2h^2)^{-1}\sum_{\sigma=\pm1}
\ee{(hx-\sigma hy)}$. Insert this in \eqref{eq:sob-wce}; the double
lattice sum produces $\mathbf 1[\mathbf h\in\Lperp]\,\mathbf
1[\boldsymbol\sigma\odot\mathbf h\in\Lperp]$. $N\ge2$ because
$\Lperp=-\Lperp$.
\end{proof}

The unshifted rule is harder: the $B_1(x)B_1(y)$ part of $\eta$ is not
shift-invariant and its Fourier series converges only conditionally,
which is why earlier analyses averaged over all $(n-1)^d$ generating
vectors \citep{kazashi2020worst,goda2025note} or treated $d=2$
\citep{nuyens2018vertex}. We use exact finite Fourier transforms on
$\Z_n$. Let $\beta(r):=r/n-\frac12$ for $r\in\{0,\dots,n-1\}$, so that
$B_1(x_{ij})=\beta(iz_j\bmod n)$, and
$\hat\beta(y):=\frac1n\sum_r\beta(r)\,\ee{(-yr/n)}$. Then
$\hat\beta(0)=-\frac1{2n}$ and, for $y\not\equiv0$ represented in
$(-\frac n2,\frac n2)$,
$|\hat\beta(y)|=\frac1{2n|\sin(\pi y/n)|}\le\frac1{4|y|}$. For
$v\subseteq\{1:d\}$ and $c\in\Z_n$ define
\[
\widehat G_v(c):=\frac1n\sum_{i=0}^{n-1}\prod_{j\in v}\beta(iz_j)\,\ee{(-ci/n)}
=\sum_{\mathbf y\in\Z_n^{v}:\ \mathbf y\cdot\mathbf z_v\equiv c}\ \prod_{j\in v}\hat\beta(y_j),
\qquad\widehat G_\emptyset(c)=\mathbf 1[c\equiv0].
\]

\begin{lemma}[Exact decomposition of the unshifted error]
\label{lem:decomp}
For any rank-1 lattice and $u\ne\emptyset$, with $w:=u\setminus v$,
\[
E_u(P)=\sum_{v\subseteq u}2^{-|w|}\sum_{\mathbf h\in(\Z\setminus0)^{w}}
r(\mathbf h)\,\big|\widehat G_v(\mathbf h\cdot\mathbf z_w)\big|^2 .
\]
All terms are nonnegative. The term $v=\emptyset$ is $2^{-|u|}$ times
the shift-averaged contribution, and $v=u$ is
$|\widehat G_u(0)|^2=Q(\prod_{j\in u}B_1(x_j))^2$.
\end{lemma}

\begin{proof}
On the lattice, $\eta(x_{ij},x_{lj})=\frac12B_2(\{(i-l)z_j/n\})+
\beta(iz_j)\beta(lz_j)$. Expand $\prod_{j\in u}$ over the set $v$ of
coordinates that take the $\beta\beta$ factor, expand
$\prod_{j\in w}B_2$ in its absolutely convergent Fourier series, and
carry out the sums over $i$ and $l$ separately. They give
$\widehat G_v(-\mathbf h\cdot\mathbf z_w)$ and $\widehat G_v(\mathbf
h\cdot\mathbf z_w)=\overline{\widehat G_v(-\mathbf h\cdot\mathbf z_w)}$.
\end{proof}

\begin{theorem}[Sobolev error and figure of merit]
\label{thm:sobolev}
Let $n$ be an odd prime, $\mathbf z\in\{1,\dots,n-1\}^d$,
$\varrho=\varrho(\mathbf z)$ and $\ell_n=1+\log_2n$. Then
\begin{align*}
e^{\mathrm{sh}}\big(P(\mathbf z)\big)^2&\le\frac{3}{\varrho^2}\sum_{u\ne\emptyset}\gamma_u\big(\tfrac32\ell_n\big)^{|u|},
&
e^2\big(\varphi(P(\mathbf z));\Hs\big)&\le\frac{3}{\varrho^2}\sum_{u\ne\emptyset}\gamma_u\big(3\ell_n\big)^{|u|},\\
e^2\big(P(\mathbf z);\Hs\big)&\le\frac{15}{\varrho^2}\sum_{u\ne\emptyset}\gamma_u\big(\tfrac32\ell_n^2\big)^{|u|}.
\end{align*}
Conversely, for every nonzero dual vector $\mathbf h^\ast$ with
$u^\ast=\supp\mathbf h^\ast$, each of the three squared errors is at
least $2\gamma_{u^\ast}(4\pi^2)^{-|u^\ast|}\varpi(\mathbf h^\ast)^{-2}$;
for $\mathbf h^\ast$ attaining $\varrho$ this is
$2\gamma_{u^\ast}(4\pi^2)^{-|u^\ast|}\varrho^{-2}$.
\end{theorem}

\begin{proof}[Proof sketch]
The first two bounds apply the box-counting argument of
Lemma~\ref{lem:fom} to Lemma~\ref{lem:sob-forms}, after reducing
$\mathbf h$ modulo $n$. For the unshifted rule fix $v\subseteq u$ in
Lemma~\ref{lem:decomp}, with $w=u\setminus v$ and both nonempty (the
other cases are simpler). The coset $Y_c=\{\mathbf y:\mathbf
y\cdot\mathbf z_v\equiv c\}$ has two properties. First, two of its
elements differ by a nonzero dual vector, so $Y_c$ is
$\varrho$-separated in $\varpi$ and each dyadic box of volume $V$
contains at most $\max(1,2V/\varrho)$ of its points. Second, if
$c=\mathbf h\cdot\mathbf z_w$ then $(\mathbf h,-\mathbf y)$ is itself a
nonzero dual vector, so \emph{every} $\mathbf y\in Y_c$ has
$\varpi(\mathbf y)\ge\varrho/\varpi(\mathbf h)$. Summing
$\prod_j|\hat\beta(y_j)|\le\prod_j(4|y_j|)^{-1}$ over boxes therefore
gives the pointwise bound
\[
|\widehat G_v(\mathbf h\cdot\mathbf z_w)|\;\le\;S(\mathbf h):=\sum_{\mathbf y\in Y_c}\prod_{j\in v}|\hat\beta(y_j)|\;\le\;4\,\ell_n^{|v|}\,\frac{\varpi(\mathbf h)}{\varrho}.
\]
Using this bound for one of the two factors of $|\widehat G_v|^2$ and
$r(\mathbf h)\le\varpi(\mathbf h)^{-2}$,
\[
\sum_{\mathbf h}r(\mathbf h)\,|\widehat G_v(\mathbf h\cdot\mathbf z_w)|^2\le
\frac{4\ell_n^{|v|}}{\varrho}\sum_{\mathbf h}\frac{S(\mathbf h)}{\varpi(\mathbf h)}
=\frac{4\ell_n^{|v|}}{\varrho}\sum_{(\mathbf h,-\mathbf y)\in\Lperp_u}\frac{\prod_{j\in v}|\hat\beta(y_j)|}{\varpi(\mathbf h)},
\]
and the last sum runs over nonzero dual vectors on $u$ with a product
weight of order $1/\varpi$, which box counting bounds by
$3\ell_n^{|u|}/\varrho$. (Divergence of $\sum_{\mathbf h}1/\varpi(\mathbf
h)$ is avoided by first reducing $\mathbf h$ modulo $n$.) Summing
$2^{-|w|}$ over $v\subseteq u$ gives the factor $(3/2)^{|u|}$. Full
details are in Appendix~\ref{app:unshifted}; the lower bound keeps the
terms $\pm\mathbf h^\ast$ in Lemmas~\ref{lem:sob-forms}
and~\ref{lem:decomp}.
\end{proof}

Theorem~\ref{thm:sobolev} says that in $\Hs$ all three rules behave
like the Korobov space with $\alpha=2$: $e^2\asymp\varrho^{-2}$ up to
$(\log n)^{2d}$. In particular the non-periodic part $B_1\otimes B_1$ of
the kernel costs the unshifted rule only logarithms.

\begin{corollary}[Subgroup lattices in $\Hs$]
\label{cor:sobolev}
Let $\mathcal R\in\{$shift-averaged, tent, unshifted$\}$ and let
$\Gamma_n$ denote the corresponding weight sum in
Theorem~\ref{thm:sobolev} (with constant $3$ or $15$ included).
(a) If $n^{1/(m-1)}\ge2(d-1)$, then for every $t$ of order $m$,
$e_{\mathcal R}^2\le4\,\Gamma_n\,n^{-2/(m-1)}$. (b) If $n=\Phi_m(a)$ is
prime and $t=a$, then
$e_{\mathcal R}^2\ge\gamma_{\{1,2\}}(8\pi^4)^{-1}n^{-2/(m-1)}$ (take
$\mathbf h^\ast=(a,-1,0,\dots,0)$ in Theorem~\ref{thm:sobolev}). (c) For
all primes $n\in[N,2N)$, $n\equiv1\pmod m$, outside the exceptional set
of Theorem~\ref{thm:generic}, and every $t$ of order $m$,
$e_{\mathcal R}^2\le\Gamma_n\big(2(m-1)^23^d(1+\ln n)^d/(\varepsilon n)\big)^2$.
\end{corollary}

\subsection{The rate through the discrepancy}
\label{sec:sobrate}

Averaging over the modulus also applies to non-periodic integrands.
For the shift-averaged and tent rules it can be applied directly to
the Fourier forms of Lemma~\ref{lem:sob-forms}.

\begin{corollary}[Non-periodic integrands]
\label{cor:avg-sob}
In the setting of Theorem~\ref{thm:avg} with $\alpha=2$, the
shift-averaged and the tent-transformed subgroup lattice rules in
$\Hs$ satisfy the bounds of Theorem~\ref{thm:avg}(b) with weights
$\gamma_u(2\pi^2)^{-|u|}$ and $\gamma_u\pi^{-2|u|}$, respectively. In
particular, for all but an $\varepsilon$-fraction of admissible primes
the deterministic tent-transformed rule with the best generator has
worst-case error $O(n^{-1/(2\lambda)})$ for every
$\lambda\in(\frac12,1]$, the rate $n^{-1+\delta}$ of
\citet{dick2014nonperiodic}, and it keeps the $O(n\log m)$ transform.
For the unshifted rule the same rate follows from
Corollary~\ref{cor:sobolev}(c).
\end{corollary}

\begin{proof}
By Lemma~\ref{lem:sob-forms}, both squared errors are sums over the
dual lattice of $\gamma_{\supp\mathbf h}r(\mathbf h)$, times $N(\mathbf
h)\le2^{|\supp\mathbf h|}$ for the tent rule, and $r(\mathbf
h)=\prod_j(2\pi^2h_j^2)^{-1}$.
\end{proof}

Theorem~\ref{thm:sobolev} passes through $\varrho$, and its
weight sums cost the unshifted rule a factor $\ell_n^{|u|}$ per subset
$u$ on top of the factor $(\log n)^d$ in $1/\varrho$. Passing
instead through the discrepancy of the point set, and then through
$\mathcal R$, removes this loss for all three rules. For a point set
$P\subset[0,1)^d$ of $n$ points and $\emptyset\ne v\subseteq\{1:d\}$ let
$P_v$ be its projection on the coordinates in $v$ and
\[
D(P_v):=\sup_{J}\Big|\frac{\#(P_v\cap J)}{n}-\mathrm{vol}(J)\Big|,
\qquad J=\textstyle\prod_{j\in v}[a_j,b_j)\subseteq[0,1)^v,
\]
its extreme discrepancy.

\begin{lemma}[Discrepancy form of the Sobolev error]
\label{lem:discform}
For every point set $P=\{\mathbf x_0,\dots,\mathbf x_{n-1}\}\subset[0,1)^d$
and $\emptyset\ne u\subseteq\{1:d\}$,
\[
E_u(P)=\int_{[0,1]^{u}}\delta_u(\mathbf t)^2\,d\mathbf t,\qquad
\delta_u(\mathbf t):=\frac1n\sum_{i=0}^{n-1}\prod_{j\in u}\big(\mathbf 1[x_{ij}>t_j]-(1-t_j)\big),
\]
and $|\delta_u(\mathbf t)|\le\sum_{\emptyset\ne v\subseteq u}D(P_v)$ for
every $\mathbf t$.
\end{lemma}

\begin{theorem}[Error bounds through the discrepancy]
\label{thm:sobrate}
Let $n$ be an odd prime, $\mathbf z\in\Z^d$, and
$\mathcal R=\mathcal R(\mathbf z):=\sum_{\mathbf 0\ne\mathbf h\in C_n\cap\Lperp(\mathbf z)}r_1(\mathbf h)$
as in Theorem~\ref{thm:lograte}. Then
\begin{align*}
e\big(P(\mathbf z);\Hs\big)&\le A_{\boldsymbol\gamma}\Big(\frac4{n+1}+\mathcal R\Big),
\qquad A_{\boldsymbol\gamma}^2:=\sum_{u\ne\emptyset}\gamma_u\big((\tfrac52)^{|u|}-1\big)^2,\\
e^{\mathrm{sh}}\big(P(\mathbf z)\big)&\le\Big(\sum_{u\ne\emptyset}\gamma_u\Big)^{1/2}\Big(\mathcal R+\frac1{\sqrt6\,n}\Big),\\
e\big(\varphi(P(\mathbf z));\Hs\big)&\le\Big(\sum_{u\ne\emptyset}2^{|u|}\gamma_u\Big)^{1/2}\Big(\mathcal R+\frac1{\sqrt6\,n}\Big).
\end{align*}
\end{theorem}

\begin{corollary}[Rates through $\mathcal R$ in $\Hs$]
\label{cor:sobrate}
Let $\mathcal Q\in\{$unshifted, shift-averaged, tent$\}$, let $A$ be
the corresponding constant of Theorem~\ref{thm:sobrate}
($A_{\boldsymbol\gamma}$, $(\sum_u\gamma_u)^{1/2}$ or
$(\sum_u2^{|u|}\gamma_u)^{1/2}$), and let $\Psi_N$ be as in
Theorem~\ref{thm:lograte}.
\begin{enumerate}
\item[(a)] In the setting of Theorem~\ref{thm:avg}, for every
$\varepsilon\in(0,1]$, all but at most $\varepsilon\pi_N$ primes
$n\in\mathcal P_N$ satisfy
\[
\min_{t\in T_n}e_{\mathcal Q}\big(P(\mathbf z(t))\big)\le A\Big(\frac4{n+1}+\frac{\Psi_N}{\varepsilon}\Big),
\]
and the same holds for $\max_{t\in T_n}$ with $\Psi_N$ replaced by
$(m-1)\Psi_N$, for its own exceptional set. Since
$\Psi_N=(1+o(1))(m-1)(2\ln N)^d\ln N/N$ and $N\le n<2N$, both bounds are
\[
e_{\mathcal Q}=O\Big(\frac{(\log n)^{d+1}}{n}\Big),
\]
with constants $A\,2^{d+1}(m-1)/\varepsilon$ and
$A\,2^{d+1}(m-1)^2/\varepsilon$ up to $1+o(1)$.
\item[(b)] For every odd prime $n$ some $\mathbf z\in\{1,\dots,n-1\}^d$
has $\mathcal R(\mathbf z)\le(3+2\ln n)^d/(n-1)$, and therefore
$e_{\mathcal Q}(P(\mathbf z))\le A\big(\frac4{n+1}+\frac{(3+2\ln n)^d}{n-1}\big)$.
\end{enumerate}
\end{corollary}

So the deterministic, fast, \emph{unshifted} subgroup lattice rule
attains, at all but an $\varepsilon$-fraction of admissible primes and
for every generator in the pool, the rate $(\log n)^{d+1}/n$, one
logarithm from the classical discrepancy bound $(\log n)^d/n$ for good
lattice points \citep[\S5]{niederreiter1992random}. This improves the
generic bound $O((\log n)^{2d}/n)$ that Corollary~\ref{cor:sobolev}(c)
gives for the unshifted rule for every $d\ge2$, and the
$(\log n)^{3d/2}/n$ it gives for the shift-averaged and tent rules for
$d\ge3$. Part (b) improves the existence bound $(\log n)^{2d-1}/n$
that Theorem~\ref{thm:sobolev} gives for unshifted rank-1 lattice rules
to the classical $(\log n)^d/n$ (Remark~\ref{rem:goda}(i)). For product
weights $A_{\boldsymbol\gamma}^2\le\prod_j(1+\frac{25}4\gamma_j)$,
which is bounded independently of $d$ when $\sum_j\gamma_j<\infty$, so
the dependence on the dimension sits only in $(3+2\ln n)^d$, as in the
classical bound. As for Theorem~\ref{thm:lograte}, the generic rate
fails at the primes $n=\Phi_m(a)$: by Theorem~\ref{thm:sobolev} each
rule has $e^2\ge2\gamma_{u^\ast}(4\pi^2)^{-|u^\ast|}\varrho^{-2}$, and
Proposition~\ref{prop:cap} bounds $\varrho$ there.
Theorem~\ref{thm:sobolev} remains the sharper statement in terms of
$\varrho$, and it is the one that gives the uniform rate. The proofs of
Lemma~\ref{lem:discform}, Theorem~\ref{thm:sobrate} and
Corollary~\ref{cor:sobrate} are in Appendix~\ref{app:match}.

\begin{remark}
\label{rem:goda}
(i) Lattices with $\varrho\ge c_dn/(\log n)^{d-1}$ exist for every prime
$n$ \citep[\S5]{niederreiter1992random}, so
Theorem~\ref{thm:sobolev} shows that unshifted rank-1 lattice rules
attain $e=O(n^{-1}(\log n)^{2d-1})$ in $\Hs$ for fixed $d$; going
through the discrepancy instead, Corollary~\ref{cor:sobrate}(b)
improves this to $e=O(n^{-1}(\log n)^{d})$ for every odd prime $n$.
\citet{goda2025note} proves $O(n^{-1/4}\sqrt{\log n})$ with a constant
that is independent of $d$ under summable weights, and asks whether the
rate can be improved; our bound improves the rate but its logarithmic
factor grows with $d$. (ii) For product weights the weight sums equal
$\prod_j(1+c\,\gamma_j\ell_n^{p})-1$ with $p\in\{1,2\}$. They are
polylogarithmic in $n$ for fixed $d$, and bounded by
$\exp(c\,\ell_n^p\sum_j\gamma_j)$ in general, which is not uniformly
bounded in $n$; dimension-independent bounds at these rates remain open.
\end{remark}

\section{Numerical validation of the theory}
\label{sec:experiments}

\begin{figure}[t]
\centering
\includegraphics[width=\linewidth]{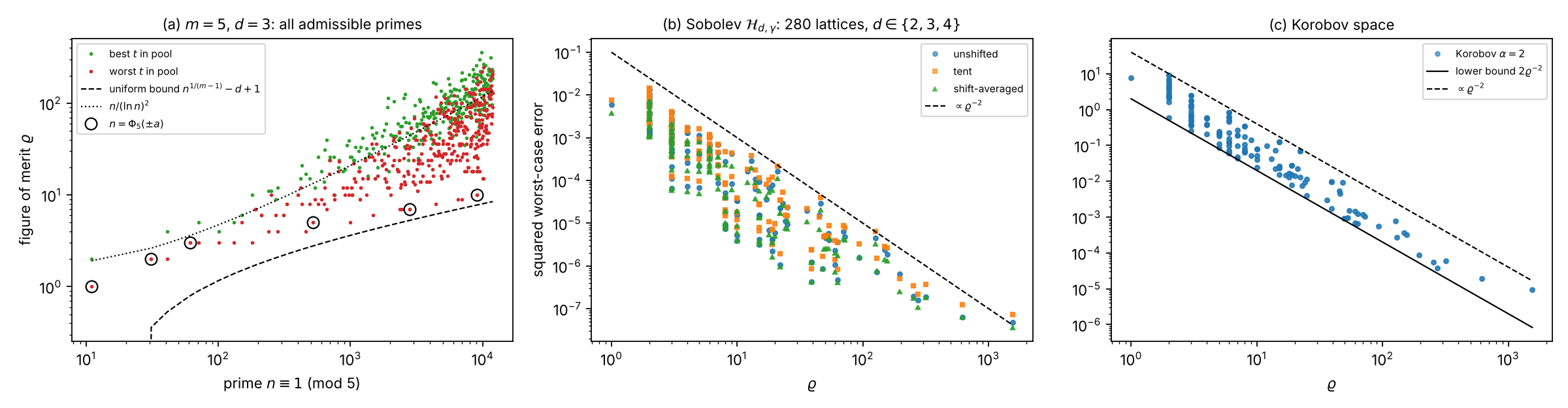}
\caption{(a) Figure of merit of subgroup lattices at every admissible
prime, best and worst generator in the pool. (b,c) Squared worst-case
error against $\varrho$ for 280 subgroup lattices.}
\label{fig:sobolev}
\end{figure}

\paragraph{Figure of merit and worst-case errors.} We compute
$\varrho(\mathbf z(t))$ exactly by enumeration, the exact squared
worst-case errors \eqref{eq:sob-wce} of the unshifted and
tent-transformed rules (cost $O(n^2d)$), the shift-averaged error, and
the Korobov error for $\alpha=2$, with $\gamma_u=1$.
Figure~\ref{fig:sobolev}(a) shows $\varrho$ for all $353$ primes
$n\equiv1\pmod5$ below $12{,}000$ and all generators ($d=3$). The lower
envelope is the uniform bound of Lemma~\ref{lem:gap}, attained at
$n=11,31,61,521,2801,9091$, where $\varrho=1,2,3,5,7,10$ is exactly the
integer $a$ of Theorem~\ref{thm:korobov}(b), while $99\%$ of the primes
have $\varrho\ge n/(\ln n)^3$ even for the worst generator
(Theorem~\ref{thm:generic}). Figure~\ref{fig:sobolev}(b,c) plots the
errors against $\varrho$ for $280$ lattices with
$(m,d)\in\{(3,2),(5,2),(5,3),(5,4),(7,4)\}$ and $n\le6000$. Every bound
of Lemma~\ref{lem:fom} and Theorem~\ref{thm:sobolev} holds, and
$e^2\varrho^2$ stays in $[3.9\times10^{-4},0.18]$ for the three Sobolev
rules and in $[2.1,37]$ for the Korobov space: the error is a function
of $\varrho$ up to a bounded factor, and the unshifted rule is as
accurate as the shift-averaged one.

\begin{figure}[t]
\centering
\includegraphics[width=\linewidth]{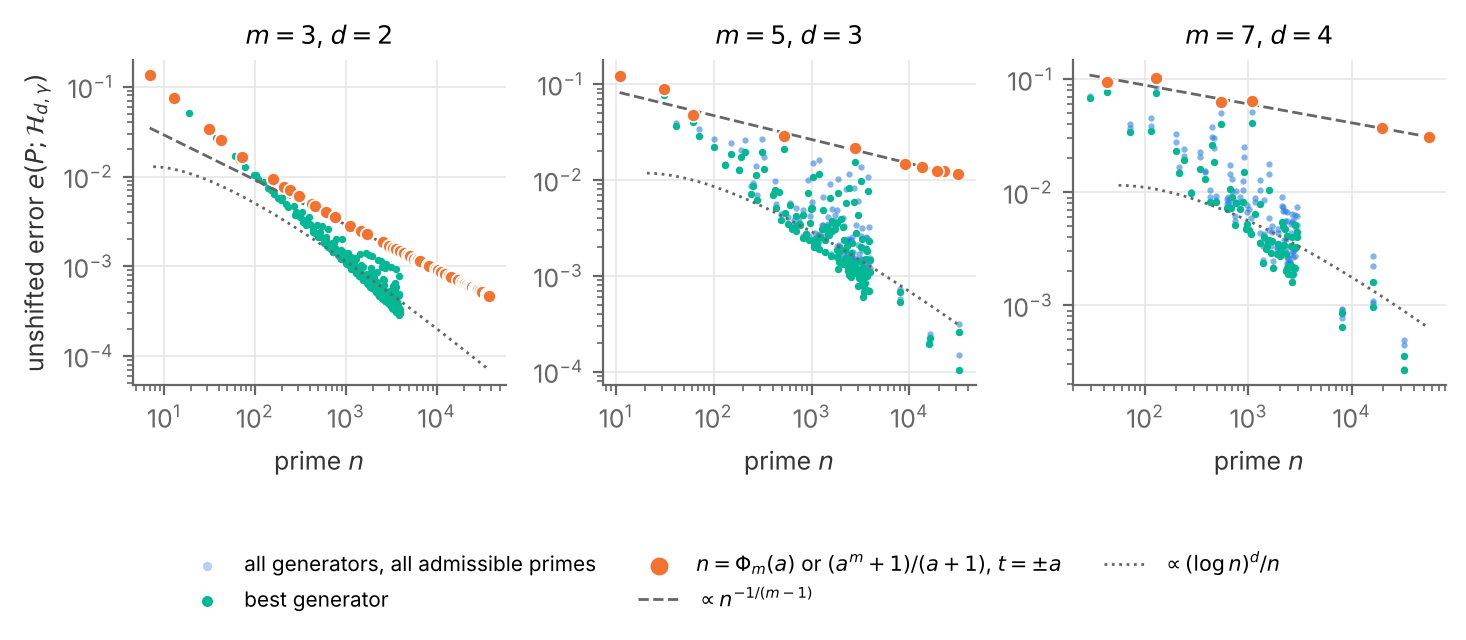}
\caption{Exact unshifted worst-case error in $\Hs$ ($\gamma_u=1$) for
every generator at every admissible prime (blue; best generator in
green) and at the cyclotomic primes (orange). Dashed: $n^{-1/(m-1)}$
(Theorem~\ref{thm:korobov}(b), Corollary~\ref{cor:sobolev}); dotted:
the classical rate $(\log n)^d/n$ (Corollary~\ref{cor:sobrate} proves
$(\log n)^{d+1}/n$), each scaled by the median of the corresponding
points.}
\label{fig:rates}
\end{figure}

\paragraph{Uniform and generic rates.} The theory predicts two rates
for the same construction. At the cyclotomic primes $n=\Phi_m(a)$ (and
$n=(a^m+1)/(a+1)$ with $t=-a$) the error is of exact order
$n^{-1/(m-1)}$ up to logarithms (Theorem~\ref{thm:korobov}(b),
Corollary~\ref{cor:sobolev}(b)); at generic primes it is
$O((\log n)^{d+1}/n)$ (Corollary~\ref{cor:sobrate}), one logarithm from
the classical $(\log n)^d/n$. To test both, we
compute the exact unshifted worst-case error \eqref{eq:sob-wce}
($\gamma_u=1$, cost $O(n^2d)$) for every generator at every admissible
prime up to $4{,}000$ ($3{,}000$ for $d=4$), for $d=3,4$ also at the
first two admissible primes above $8{,}000$, $16{,}000$ and $32{,}000$,
and at all $128$
cyclotomic primes up to $4\times10^4$ ($6\times10^4$ for $m=7$), for
$(m,d)=(3,2),(5,3),(7,4)$. Figure~\ref{fig:rates} shows the two regimes
separating as predicted. At the cyclotomic primes the fitted exponents
are $-0.508$, $-0.235$, $-0.163$ against $-1/(m-1)=-0.5,-0.25,-0.167$
(fits over $n\ge1000$ for $m=3$, $n\ge500$ otherwise), and
$e\,n^{1/(m-1)}$ lies in $[0.091,0.36]$, $[0.13,0.22]$, $[0.18,0.23]$,
above the lower bound $(8\pi^4)^{-1/2}=0.036$ of
Corollary~\ref{cor:sobolev}(b). At the other primes the best generator
has $e\,n/(\ln n)^d$ in a band of width a factor $2.2$, $4.4$, $4.3$
between its $10\%$ and $90\%$ quantiles, consistent with the classical
$(\log n)^d/n$, and the bound of Theorem~\ref{thm:sobrate} holds for
all $1{,}558$ pairs (the error is at most $1\%$ of it, so its constant
is pessimistic).

\begin{figure}[t]
\centering
\includegraphics[width=\linewidth]{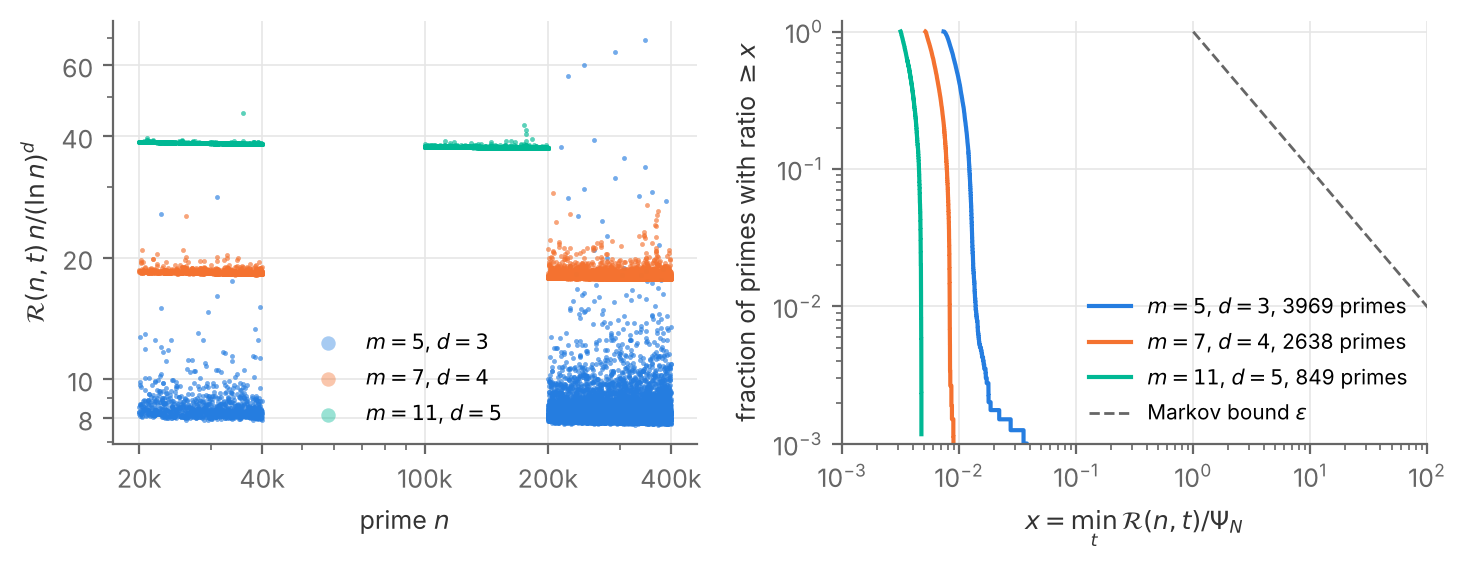}
\caption{Left: $\mathcal R(n,t)\,n/(\ln n)^d$ for every generator at
every admissible prime in $[N,2N)$, $N=2\times10^4$ and
$N=2\times10^5$ ($10^5$ for $m=11$). Right: fraction of primes whose
best generator has $\mathcal R\ge x\Psi_N$, against the Markov bound
used in Corollary~\ref{cor:sobrate}.}
\label{fig:modavg}
\end{figure}

\paragraph{Averaging over the modulus.} The generic-prime results rest
on one inequality: the mean of $\mathcal R(n,t)$ over all admissible
pairs in $[N,2N)$ is at most $\Psi_N\approx(m-1)(2\ln N)^d\ln N/N$
(Theorem~\ref{thm:lograte}(a)), after which Markov's inequality bounds
the fraction of bad primes. We compute $\mathcal R(n,t)$ exactly, in
$O(nd)$ by a length-$n$ FFT, for every generator at every admissible
prime in $[N,2N)$, for $(m,d)=(5,3),(7,4),(11,5),(13,6)$ and
$N$ from $2\times10^3$ to $2\times10^5$ (Table~\ref{tab:modavg}), in
total about $8{,}800$ primes. The mean is $0.003$--$0.014$ times
$\Psi_N$ in every case. The normalized value $\mathcal R\,n/(\ln n)^d$ has median
$8.7$, $8.3$, $8.2$ for $(5,3)$ at $N=2\times10^3,2\times10^4,2\times10^5$,
and $19.2$, $18.4$, $17.9$ for $(7,4)$: it does not grow with $n$, so
$\mathcal R$ behaves like $(\log n)^d/n$, one logarithm better than the
proven bound (Figure~\ref{fig:modavg}, left). The fraction of primes
whose best generator exceeds $x\Psi_N$ falls far below the Markov bound
$1/x$, and reaches zero before $x=0.05$ in every case (right): the
exceptional set allowed by the theory is not empty in the worst case
(the primes $\Phi_m(a)$), but at these sizes it is much smaller than the
bound allows.

\paragraph{Fast transform.} Proposition~\ref{prop:fast} is checked
against direct evaluation to rounding error, and its $O(n\log m)$ cost
is visible in wall-clock time (Appendix~\ref{app:fast},
Tables~\ref{tab:correctness} and~\ref{tab:timing}).

\section{Discussion and limitations}
\label{sec:discussion}

The worst-case error of a subgroup lattice is governed by the figure of
merit of its dual lattice, in the Korobov space and, through
Lemma~\ref{lem:decomp}, for non-periodic integrands without random
shifts. Cyclotomic resultants bound that figure of merit from below for
every modulus, sharply, and show that it is nearly maximal for all but a
sparse set of moduli. The limitations are explicit. The uniform exponent degrades with
$m\ge d+1$ and cannot be improved at the primes $n=\Phi_m(a)$; the
near-optimal rate holds only at generic primes, and for non-periodic
integrands our generic rate $(\log n)^{d+1}/n$ is one logarithm above
the classical one; all logarithmic factors have exponents proportional to
$d$, so the bounds are not dimension-independent and say little at
$d\ge128$; and $n$, $m$ must be prime. Open questions: a deterministic
rule for a good prime $n$; whether the best-generator exponent
$1/(3(d-1))$ of Theorem~\ref{thm:heights} can be raised to the $1/d$
seen in experiments; whether the modulus average can be improved to
$(\log n)^d/n$, as the experiments suggest; and dimension-independent
versions of Theorem~\ref{thm:sobolev}.

\bibliography{references}

\newpage
\appendix

\section{Proofs for Section~\ref{sec:fast}: the fast transform}
\label{app:fast}

\begin{proofof}{Proposition~\ref{prop:fast}, aggregation}
Fix $j\in\{1,\dots,m\}$. Since $t^{j-1}\in\Fnx$, $l\mapsto
r:=lt^{j-1}\bmod n$ is a bijection of $\{0,\dots,n-1\}$, so
$Y_j=\sum_{r=0}^{n-1}\Psi(r/n)\,v_{rt^{-(j-1)}\bmod n}$. The term $r=0$
is $\Psi(0)v_0$; it does not vanish in general. On $\Fnx$, $r\mapsto
rt^{-1}$ permutes each coset $C=\{c,ct^{-1},\dots,ct^{-(m-1)}\}$
cyclically (Lemma~\ref{lem:coset}). With $a_i:=\Psi(ct^{-i}/n)$ and
$b_i:=v_{ct^{-i}}$ (indices mod $m$),
\[
\sum_{r\in C}\Psi(r/n)\,v_{rt^{-(j-1)}}=\sum_{i=0}^{m-1}a_i\,b_{(i+j-1)\bmod
m}=\corr(a,b)[j-1].
\]
Hence $Y_j=\Psi(0)v_0+\sum_{s=1}^q\corr(a^{(s)},b^{(s)})[j-1]$. Each
correlation is $\mathrm{IFFT}(\overline{\mathrm{FFT}(a)}\cdot\mathrm{FFT}(b))$,
which costs $O(m\log m)$ \citep{cooley1965algorithm}, so the total is
$O(qm\log m)+O(n)=O(n\log m)$, with exactly $n$ evaluations of $\Psi$
and $O(n)$ memory if cosets are processed one at a time.
\end{proofof}

\begin{proofof}{Proposition~\ref{prop:fast}, expansion}
$u_0=\Psi(0)\sum_jw_j$. For $l\ne0$ write $l=ct^{-i}$ in its coset and
set $\phi_k:=\Psi(\{ct^k/n\})$. Then $lt^{j-1}=ct^{j-1-i}$ and
$u_l=\sum_{k=0}^{m-1}\phi_{(k-i)\bmod m}w_{k+1}=\corr(\phi,w)[i]$. One
correlation per coset supplies all $m$ entries of $u$ on that coset,
and $\mathrm{FFT}(w)$ is computed once. The total cost is $O(n\log m)$.
\end{proofof}

\begin{figure}[h]
\centering
\fbox{\begin{minipage}{0.93\linewidth}
\textbf{Algorithm 1} (aggregation $Y=\Psi(X)^\top v$; the expansion
$u=\Psi(X)w$ is its transpose, Algorithm 2)
\begin{algorithmic}[1]
\Require prime $n$; $t$ of order $m\mid n-1$; map $\Psi$; $v\in\R^n$
\State $Y\gets\Psi(0)\,v_0\,\mathbf 1_m$; \ choose representatives $c_1,\dots,c_q$ of the cosets of $\langle t\rangle$
\For{$s=1,\dots,q$}
\State $a_i\gets\Psi\big((c_st^{-i}\bmod n)/n\big)$, $b_i\gets v_{c_st^{-i}\bmod n}$, $i=0,\dots,m-1$
\State $Y\gets Y+\mathrm{IFFT}\big(\overline{\mathrm{FFT}(a)}\cdot\mathrm{FFT}(b)\big)$ \Comment{length-$m$ cyclic correlation}
\EndFor
\State \Return $Y$ (its first $d$ entries are the lattice coordinates)
\end{algorithmic}
\end{minipage}}
\end{figure}

\begin{figure}[h]
\centering
\fbox{\begin{minipage}{0.93\linewidth}
\textbf{Algorithm 2} (expansion $u=\Psi(X)w$)
\begin{algorithmic}[1]
\Require prime $n$; $t$ of order $m\mid n-1$; $\Psi$; $w\in\R^m$
\State $u_0\gets\Psi(0)\sum_jw_j$; \ $F\gets\mathrm{FFT}(w)$; \ coset representatives $c_1,\dots,c_q$
\For{$s=1,\dots,q$}
\State $\phi_k\gets\Psi\big((c_st^k\bmod n)/n\big)$, $k=0,\dots,m-1$;\quad $r\gets\mathrm{IFFT}(\overline{\mathrm{FFT}(\phi)}\cdot F)$
\State $u_{c_st^{-i}\bmod n}\gets r_i$ for $i=0,\dots,m-1$
\EndFor
\State \Return $u$
\end{algorithmic}
\end{minipage}}
\end{figure}

\paragraph{Numerical verification.} Tables~\ref{tab:correctness}
and~\ref{tab:timing} use the identity and three nonlinear maps that
occur in practice: the Gaussian inverse CDF at cell midpoints,
$\Psi(x)=\Phi^{-1}(x+\frac1{2n})$, which turns the lattice into a
Gaussian sample set for random Fourier features; $\Psi(x)=e^{x}$, the
positive features of softmax attention; and
$\Psi(x)=\max(0,2x-1)$ (ReLU). The first two have $\Psi(0)\ne0$, so the
term $r=0$ of the proof is exercised. With $v,w$ i.i.d.\
$\mathcal N(0,1)$, all discrepancies against direct evaluation are at
rounding level (Table~\ref{tab:correctness}). Table~\ref{tab:timing}
reports single-threaded \texttt{numpy} timings at $d=50$, $m=53$ (best
of 3; direct evaluation forms the $n\times m$ matrix). For
$Y=\Psi(X)^\top v$ the coset-FFT is $6$--$13\times$ faster than direct
evaluation for the identity, $7$--$15\times$ for $\exp$, $8$--$15\times$
for ReLU and $13$--$20\times$ for $\Phi^{-1}$ over
$n\in[1.6\times10^4,1.5\times10^6]$; the gain grows with the cost of
$\Psi$, since direct evaluation calls $\Psi$ $nm$ times and the
coset-FFT $n$ times. For the transpose $u=\Psi(X)w$ the speed-ups are
$8$--$16\times$, $8$--$17\times$, $10$--$18\times$ and $15$--$23\times$.
The relative error of the timed fast results is at most
$4.4\times10^{-14}$.

\begin{table}[h]
\centering
\small
\caption{Maximum absolute error of the fast algorithms against direct
$O(nm)$ evaluation, for $\Psi=\mathrm{id}$,
$\Psi(x)=\Phi^{-1}(x+\frac1{2n})$, $\Psi(x)=e^x$ and
$\Psi(x)=\max(0,2x-1)$.}
\label{tab:correctness}
\begin{tabular}{@{}rrrlrr@{}}
\toprule
$n$ & $m$ & $d$ & $\Psi$ & err $Y$ (Alg.~1) & err $u$ (Alg.~2)\\
\midrule
113 & 7 & 5 & $\mathrm{id}$ & $2.0\times10^{-15}$ & $8.9\times10^{-16}$\\
 & &  & $\Phi^{-1}$ & $7.1\times10^{-15}$ & $1.8\times10^{-15}$\\
 & &  & $\exp$ & $1.2\times10^{-14}$ & $2.7\times10^{-15}$\\
 & &  & ReLU & $1.8\times10^{-15}$ & $8.9\times10^{-16}$\\
\addlinespace[2pt]
1{,}321 & 11 & 8 & $\mathrm{id}$ & $7.1\times10^{-14}$ & $1.3\times10^{-15}$\\
 & &  & $\Phi^{-1}$ & $7.1\times10^{-14}$ & $5.3\times10^{-15}$\\
 & &  & $\exp$ & $2.0\times10^{-13}$ & $3.1\times10^{-15}$\\
 & &  & ReLU & $1.9\times10^{-14}$ & $1.3\times10^{-15}$\\
\addlinespace[2pt]
2{,}029 & 13 & 9 & $\mathrm{id}$ & $7.1\times10^{-14}$ & $3.6\times10^{-15}$\\
 & &  & $\Phi^{-1}$ & $3.1\times10^{-13}$ & $5.3\times10^{-15}$\\
 & &  & $\exp$ & $1.7\times10^{-13}$ & $6.2\times10^{-15}$\\
 & &  & ReLU & $3.6\times10^{-14}$ & $1.8\times10^{-15}$\\
\addlinespace[2pt]
919 & 17 & 12 & $\mathrm{id}$ & $1.4\times10^{-14}$ & $2.7\times10^{-15}$\\
 & &  & $\Phi^{-1}$ & $5.0\times10^{-14}$ & $3.6\times10^{-15}$\\
 & &  & $\exp$ & $3.6\times10^{-14}$ & $5.3\times10^{-15}$\\
 & &  & ReLU & $2.5\times10^{-14}$ & $1.3\times10^{-15}$\\
\addlinespace[2pt]
11{,}317 & 23 & 15 & $\mathrm{id}$ & $1.5\times10^{-13}$ & $3.6\times10^{-15}$\\
 & &  & $\Phi^{-1}$ & $6.5\times10^{-13}$ & $6.2\times10^{-15}$\\
 & &  & $\exp$ & $9.9\times10^{-13}$ & $7.6\times10^{-15}$\\
 & &  & ReLU & $3.7\times10^{-13}$ & $2.7\times10^{-15}$\\
\bottomrule
\end{tabular}
\end{table}

\begin{table}[h]
\centering
\small
\setlength{\tabcolsep}{4pt}
\caption{Wall-clock time (s, best of 3) for $Y=\Psi(X)^\top v$ with
$d=50$, $m=53$: direct $O(nm)$ evaluation (dir.) against the coset-FFT
(fast).}
\label{tab:timing}
\begin{tabular}{@{}rrrrrrrrrr@{}}
\toprule
& & \multicolumn{2}{c}{$\mathrm{id}$} & \multicolumn{2}{c}{$\Phi^{-1}(x+\frac1{2n})$} & \multicolumn{2}{c}{$e^x$} & \multicolumn{2}{c}{$\max(0,2x-1)$}\\
\cmidrule(lr){3-4}\cmidrule(lr){5-6}\cmidrule(lr){7-8}\cmidrule(lr){9-10}
$n$ & $q$ & dir. & fast & dir. & fast & dir. & fast & dir. & fast\\
\midrule
16{,}007 & 302 & 0.005 & 0.0009 & 0.017 & 0.0012 & 0.007 & 0.0010 & 0.008 & 0.0010\\
57{,}559 & 1{,}086 & 0.026 & 0.0031 & 0.069 & 0.0046 & 0.036 & 0.0037 & 0.039 & 0.0036\\
132{,}607 & 2{,}502 & 0.069 & 0.0076 & 0.166 & 0.0094 & 0.085 & 0.0078 & 0.094 & 0.0079\\
337{,}081 & 6{,}360 & 0.186 & 0.0191 & 0.425 & 0.0235 & 0.221 & 0.0200 & 0.247 & 0.0203\\
717{,}091 & 13{,}530 & 0.486 & 0.0439 & 0.997 & 0.0518 & 0.570 & 0.0442 & 0.636 & 0.0453\\
1{,}500{,}007 & 28{,}302 & 1.212 & 0.0961 & 2.289 & 0.1137 & 1.404 & 0.0953 & 1.540 & 0.1007\\
\bottomrule
\end{tabular}
\end{table}

\section{Proofs for Section~\ref{sec:gap}}
\label{app:korobov}

Throughout the appendices, a \emph{signed dyadic box} in $\Z^k$ with
level vector $\boldsymbol\kappa\in\mathbb N_0^k$ and signs
$\boldsymbol\sigma\in\{\pm1\}^k$ is
$\mathfrak B(\boldsymbol\kappa,\boldsymbol\sigma):=\{\mathbf y\in\Z^k:
2^{\kappa_j}\le\sigma_jy_j<2^{\kappa_j+1}\ \forall j\}$, and
$|\boldsymbol\kappa|:=\sum_j\kappa_j$. Every $\mathbf y$ in the box has
$2^{|\boldsymbol\kappa|}\le\varpi(\mathbf y)<2^{|\boldsymbol\kappa|+k}$.

\begin{lemma}[Box counting]
\label{lem:box}
Let $\varrho\ge1$ and let $Y\subset\Z^k$ satisfy $\varpi(\mathbf
y-\mathbf y')\ge\varrho$ for all distinct $\mathbf y,\mathbf y'\in Y$.
Then $|Y\cap\mathfrak B(\boldsymbol\kappa,\boldsymbol\sigma)|\le
\max\big(1,2^{|\boldsymbol\kappa|+1}/\varrho\big)$.
\end{lemma}

\begin{proof}
Choose $\boldsymbol\kappa'\le\boldsymbol\kappa$ componentwise with
$|\boldsymbol\kappa'|=\min(|\boldsymbol\kappa|,\lceil\log_2\varrho\rceil-1)$
if $\varrho>1$, and $\boldsymbol\kappa'=\mathbf 0$ if $\varrho=1$. Split
each side of the box, which contains $2^{\kappa_j}$ consecutive
integers, into $2^{\kappa_j-\kappa_j'}$ blocks of $2^{\kappa'_j}$
consecutive integers. Two distinct points of $Y$ in the same product
block differ by $\mathbf d$ with $|d_j|\le2^{\kappa'_j}-1$, so
$\varpi(\mathbf d)\le2^{|\boldsymbol\kappa'|}<\varrho$ when $\varrho>1$,
a contradiction; when $\varrho=1$ the blocks are single points. Hence
$|Y\cap\mathfrak B|\le2^{|\boldsymbol\kappa|-|\boldsymbol\kappa'|}$,
which is $1$ or at most $2^{|\boldsymbol\kappa|}/2^{\lceil\log_2\varrho\rceil-1}
\le2^{|\boldsymbol\kappa|+1}/\varrho$.
\end{proof}

\begin{proofof}{Lemma~\ref{lem:fom}}
\emph{Lower bound.} If $\mathbf h^\ast$ attains $\varrho$, then
$\pm\mathbf h^\ast$ are distinct terms of \eqref{eq:aliasing}, each
equal to $\varrho^{-\alpha}$.

\emph{Upper bound.} Group the nonzero dual vectors by support $s$,
$|s|=k\ge1$, sign pattern, and level vector
$\boldsymbol\kappa\in\mathbb N_0^s$, and write $K=|\boldsymbol\kappa|$.
The dual vectors with support in $s$ form a set to which
Lemma~\ref{lem:box} applies (differences are dual). A box can contain a
dual vector only if $2^{K+k}>\varrho$, and then it contains at most
$\max(1,2^{K+1}/\varrho)\le2^{K+d}/\varrho$ of them, each with
$r_\alpha\le2^{-\alpha K}$. With $x:=2^{1-\alpha}$,
$K_0:=\min\{K\ge0:2^{K+k}>\varrho\}$, and $\binom{K+k-1}{k-1}$ level
vectors of weight $K$, one support and sign pattern contributes at most
\[
\frac{2^d}{\varrho}\sum_{K\ge K_0}\binom{K+k-1}{k-1}x^{K}
\le\frac{2^d}{\varrho}\,x^{K_0}\binom{K_0+k-1}{k-1}(1-x)^{-k},
\]
using $\binom{a+b+k-1}{k-1}\le\binom{a+k-1}{k-1}\binom{b+k-1}{k-1}$ and
$\sum_{b\ge0}\binom{b+k-1}{k-1}x^b=(1-x)^{-k}$. Now
$x^{K_0}<(\varrho2^{-k})^{-(\alpha-1)}\le2^{d(\alpha-1)}\varrho^{-(\alpha-1)}$
and, since $K_0\le\log_2\varrho\le\log_2n$,
$\binom{K_0+k-1}{k-1}\le(K_0+1)^{k-1}\le\ell_n^{d-1}$. Summing over the
$2^k$ sign patterns and the $\binom dk$ supports,
\[
e^2\le2^{d\alpha}\varrho^{-\alpha}\ell_n^{d-1}\sum_{k=1}^d\binom dk\Big(\frac{2}{1-x}\Big)^k
\le c_{d,\alpha}\,\ell_n^{d-1}\varrho^{-\alpha}.
\]
\end{proofof}

\paragraph{Remarks.} (i) The uniform bound of Lemma~\ref{lem:gap} and the
values of $\varrho$ at the primes of Theorem~\ref{thm:korobov}(b) were
verified by exhaustive search (Figure~\ref{fig:sobolev}(a)); the
enumeration routine was itself checked against brute force over the full
box for $(n,m,d)\in\{(31,5,2),(31,5,3),(61,5,4),(71,7,3),(211,5,3)\}$.
(ii) For $n=11$, $m=5$: $t=4$ has order $5$, the pool is $\{3,4,5,9\}$,
and for $d=3$, $\mathbf z(4)=(1,4,5)$, $\mathbf z(3)=(1,3,9)$.
(iii) Since $n\mid a^m-1$ in Theorem~\ref{thm:korobov}(b), all
generators $a^k$ are explicit; for $d=m-1$ every generator in the pool
has a dual vector of the form $a\mathbf e_i-\mathbf e_j$ up to
reversal, whereas for $d<m-1$ some generators can have larger
$\varrho$ (compare the two point clouds in Figure~\ref{fig:sobolev}(a)).

\section{The pool and the choice of $m$: proofs for \S\ref{sec:pool}}
\label{app:pool}

Write $L_s:=\{(x,y)\in\Z^2:x+yt^s\equiv0\pmod n\}$, so that
$g(s)=\min\{\varpi(x,y):(0,0)\ne(x,y)\in L_s\}$. Since $(x,y)\in L_s$
iff $(y,x)\in L_{-s}$, $g(s)=g(-s)$. A vector of $L_s$ with a zero
entry has $\varpi\ge n$. Hence, if $g(s)<n$, a minimiser has $xy\ne0$,
and it is primitive (dividing by $\gcd(x,y)<n$ stays in $L_s$ because
$n$ is prime), with $g(s)=|xy|$. By Lemma~\ref{lem:gap} with $d=2$,
$g(s)\ge n^{1/(m-1)}-1$.

\begin{proofof}{Theorem~\ref{thm:pool}}
(a) The $j$-th coordinate of the point with index $l$ of
$P(\mathbf z(t^c))$ is $\{lt^{cj}/n\}$, and $\{cj:0\le j\le m-2\}=
\Z_m\setminus\{-c\}$. Replacing $l$ by $l\,t^{c-1}$, a bijection of
$\Z_n$, the exponents become $\Z_m\setminus\{-1\}=\{0,\dots,m-2\}$. So
$P(\mathbf z(t^c))$ is the image of $P(\mathbf z(t))$ under the
coordinate permutation $j\mapsto cj+c-1\bmod m$.

(b) If $m\le2d-1$ then $d-1\ge(m-1)/2$, so
$\{\pm c\delta:1\le\delta\le d-1\}=\Z_m\setminus\{0\}$ for every
$c\not\equiv0$, and $g(s)=g(-s)$ gives
$\varrho_2(t^c)=\min_{s\ne0}g(s)$. If $n=\Phi_m(a)$ and $t=a$, then
$(a,-1)\in L_1$, so $\min_sg(s)\le a$; apply Lemma~\ref{lem:fom}.

(c) We may assume $g(s)<n$ and $g(ks)<n$. Let $(x,y)$ and $(u,v)$ be
primitive minimisers of $L_s$ and $L_{ks}$, and $A=|xy|$. From
$-x/y\equiv t^s$ and $-u/v\equiv t^{ks}$ we get
$W:=(-x)^kv+uy^k\equiv0\pmod n$. If $W=0$, then $uy^k=-(-x)^kv$ with
$\gcd(x,y)=\gcd(u,v)=1$ forces $|u|=|x|^k$, $|v|=|y|^k$, so
$g(ks)=A^k$. Otherwise $n\le|W|\le\max(|x|,|y|)^k(|u|+|v|)\le
A^k(|uv|+1)$.

(d) Let $s_0$ minimise $g$ and $A=g(s_0)\ge A_0:=n^{1/(m-1)}-1$; if
$A=n$ there is nothing to prove. There are $2(d-1)<m-1$ residues
$\pm s_0\delta^{-1}$, $1\le\delta\le d-1$, so we can choose
$c\not\equiv0$ outside this set. Then for each $\delta$,
$c\delta\equiv\pm k_\delta s_0$ with $2\le k_\delta\le h:=(m-1)/2$, and
by (c), $g(c\delta)\ge\min(A^{k_\delta},nA^{-k_\delta}-1)\ge
\min(A^2,nA^{-h}-1)$; also $g(c\delta)\ge A$. If $A^2\le nA^{-h}-1$ we
get $g(c\delta)\ge A^2\ge A_0^2$. Otherwise
$g(c\delta)\ge\max(A,nA^{-h}-1)\ge n^{1/(h+1)}-1$, by distinguishing
$A\ge n^{1/(h+1)}$ and $A<n^{1/(h+1)}$.

(e) Let $\mathbf h$ be a dual vector with $\|\mathbf
h\|_1<X_0:=n^{1/(2(d-1))}$. $P_{\mathbf h}$ is not constant (a
constant dual vector has $\|\mathbf h\|_1\ge n$). Factor $P_{\mathbf
h}$ over $\Z$; its content is smaller than $n$ and $n$ is prime, so
some irreducible factor $f$ of degree $e\ge1$ has $f(t)\equiv0\pmod
n$. Its Mahler measure satisfies $M(f)\le M(P_{\mathbf h})\le\|\mathbf
h\|_2<X_0$. Let $\mathbf g$ be another dual vector with $\|\mathbf
g\|_1<X_0$. The resultant $\Res(f,P_{\mathbf g})$ is an integer
combination $Uf+VP_{\mathbf g}$ with $U,V\in\Z[x]$, so it is divisible
by $n$. If $\theta_1,\dots,\theta_e$ are the roots of $f$,
\[
|\Res(f,P_{\mathbf g})|=|\mathrm{lc}(f)|^{\deg P_{\mathbf g}}\prod_{i}|P_{\mathbf g}(\theta_i)|
\le\|\mathbf g\|_1^{\,e}\,M(f)^{d-1}<X_0^{2(d-1)}=n,
\]
using $|P_{\mathbf g}(\theta)|\le\|\mathbf g\|_1\max(1,|\theta|)^{d-1}$.
Hence the resultant vanishes and $f\mid P_{\mathbf g}$. The last
statement holds because every dual vector has $\|\mathbf h\|_1\ge
n^{1/(m-1)}$ (proof of Lemma~\ref{lem:gap}).
\end{proofof}

\begin{corollary}[Order-two weights]
\label{cor:order2}
Let $m\ge2d+1$ and let $t^c$ be the generator of
Theorem~\ref{thm:pool}(d). Then \eqref{eq:order2} holds. If moreover
$\gamma_u=0$ for $|u|\ge3$, then
\[
e^2\big(P(\mathbf z(t^c));\Hs\big)\le15\Big[\tfrac32\ell_n^2\,n^{-2}\sum_j\gamma_{\{j\}}
+\tfrac94\ell_n^4\,(\varrho_2^\ast)^{-2}\sum_{i<j}\gamma_{\{i,j\}}\Big],
\]
and the analogous bounds with the constants of
Theorem~\ref{thm:sobolev} hold for the shift-averaged and
tent-transformed rules.
\end{corollary}

\begin{proof}
A dual vector supported on one coordinate is a multiple of $n$, which
gives $2d\zeta(\alpha)n^{-\alpha}$. Dual vectors supported on $\{i,j\}$
form the dual of the two-dimensional lattice $(1,t^{c(j-i)})$, whose
figure of merit is at least $\varrho_2^\ast$; apply
Lemma~\ref{lem:fom} with $d=2$. For $\Hs$, the proof of
Theorem~\ref{thm:sobolev} bounds each $E_u$ using only the dual lattice
on $u$ and on subsets of $u$, so $E_u\le15(\frac32\ell_n^2)^{|u|}/\varrho_u^2$
with $\varrho_u$ the figure of merit of the projection on $u$;
$\varrho_{\{j\}}=n$ and $\varrho_{\{i,j\}}\ge\varrho_2^\ast$.
\end{proof}

\begin{theorem}[Best generator at generic primes]
\label{thm:bestgeneric}
Let $N\ge2d$ and $1\le B\le N-d+1$. The number of primes $n\in[N,2N)$,
$n\equiv1\pmod m$, for which \emph{every} $t$ of order $m$ has
$\varrho(\mathbf z(t))\le B$ is at most $3^dB(1+\ln B)^{d-1}$.
\end{theorem}

\begin{proof}
For an admissible prime $n$ with generators $t_1,\dots,t_{m-1}$ and
$\mathbf h\ne\mathbf 0$ let $N_{\mathbf h}(n):=\#\{i:\mathbf
h\cdot\mathbf z(t_i)\equiv0\pmod n\}$. Since $m\mid n-1$, $n$ splits
in $\Z[\zeta_m]$ into $m-1$ distinct primes
$\mathfrak p_i=(n,\zeta_m-t_i)$ of norm $n$
\citep[Thm.~2.13]{washington1997introduction}, and $\mathbf h$ is dual
for $t_i$ iff $P_{\mathbf h}(\zeta_m)\in\mathfrak p_i$. As
$R(\mathbf h)$ is the norm of $P_{\mathbf h}(\zeta_m)$, unique
factorisation of ideals gives $n^{N_{\mathbf h}(n)}\mid R(\mathbf h)$,
and therefore $\prod_nn^{N_{\mathbf h}(n)}$ divides $R(\mathbf h)\ne0$.
If $\varpi(\mathbf h)\le B$ then $|R(\mathbf h)|\le N^{m-1}$, so
$\sum_{n\ge N}N_{\mathbf h}(n)\le m-1$. A prime at which every
generator has $\varrho\le B$ contributes at least $m-1$ to
$\sum_{\mathbf h:\varpi(\mathbf h)\le B}N_{\mathbf h}(n)$. Summing over
such primes, their number is at most the number of $\mathbf h$ with
$\varpi(\mathbf h)\le B$, which is at most $3^dB(1+\ln B)^{d-1}$.
\end{proof}

\paragraph{Numerical evidence.} Parts (c) and (d) of
Theorem~\ref{thm:pool} were checked on $17{,}760$ triples $(n,s,k)$ with
$m\in\{5,7,11,13\}$, and part (e) by enumerating all short dual vectors
at eight primes; for instance at $n=8191$, $m=13$, $d=4$ the common
factors for the generators that have short dual vectors are $2x-1$,
$2x^2-1$ and $x^3-2$. Table~\ref{tab:pool} lists the figure of merit
of every generator class at primes $n=\Phi_m(\pm a)$: for $m\le2d-1$
all classes are stuck at $a$, and for $m\ge2d+1$ the best class reaches
$a^2$ or $a^3$. Table~\ref{tab:mscan} compares choices of $m$ at
generic primes: for $d=m-1$ the pool is degenerate, and for larger $m$
the best generator is $2$--$3$ times more accurate than the median one,
while the median itself does not improve with $m$.

\begin{table}[h]
\centering
\small
\caption{Figure of merit $\varrho(\mathbf z(t^c))$ for the $(m-1)/2$
classes $c\sim-c$ of generators at primes $n=\Phi_m(a)$ or
$n=(a^m+1)/(a+1)$.}
\label{tab:pool}
\begin{tabular}{@{}rrrrll@{}}
\toprule
$m$ & $d$ & $n$ & $a$ & regime & $\varrho$ over the pool\\
\midrule
5 & 3 & 2801 & 7 & $m=2d-1$ & 7, 7\\
5 & 3 & 30941 & 13 & $m=2d-1$ & 13, 13\\
7 & 4 & 1093 & 3 & $m=2d-1$ & 3, 3, 3\\
7 & 4 & 19531 & 5 & $m=2d-1$ & 5, 5, 5\\
7 & 3 & 1093 & 3 & $m=2d+1$ & 3, 9, 3\\
7 & 3 & 19531 & 5 & $m=2d+1$ & 5, 25, 5\\
11 & 3 & 683 & 2 & $m\ge2d+1$ & 2, 4, 8, 8, 2\\
13 & 4 & 8191 & 2 & $m\ge2d+1$ & 2, 4, 8, 2, 4, 2\\
\bottomrule
\end{tabular}
\end{table}

\begin{table}[h]
\centering
\small
\caption{Korobov squared error ($\alpha=2$) over 25 primes
$n\in[300,3\times10^5]$: fitted log--log slope and geometric mean over
the 8 largest primes, for the best, median and worst generator.}
\label{tab:mscan}
\begin{tabular}{@{}rrlrrrrrr@{}}
\toprule
 & & & \multicolumn{3}{c}{slope} & \multicolumn{3}{c}{$e^2$ at large $n$}\\
$d$ & $m$ & regime & best & med. & worst & best & med. & worst\\
\midrule
4 & 5 & $d=m-1$ & $-1.33$ & $-1.33$ & $-1.33$ & $2.7\mathrm{e}{-4}$ & $2.7\mathrm{e}{-4}$ & $2.7\mathrm{e}{-4}$\\
4 & 7 & $m=2d-1$ & $-1.43$ & $-1.39$ & $-1.33$ & $1.6\mathrm{e}{-4}$ & $2.5\mathrm{e}{-4}$ & $5.8\mathrm{e}{-4}$\\
4 & 11 & $m\ge2d+1$ & $-1.43$ & $-1.31$ & $-1.16$ & $1.4\mathrm{e}{-4}$ & $3.5\mathrm{e}{-4}$ & $2.4\mathrm{e}{-3}$\\
4 & 17 & $m\ge2d+1$ & $-1.47$ & $-1.40$ & $-1.14$ & $1.2\mathrm{e}{-4}$ & $2.7\mathrm{e}{-4}$ & $2.7\mathrm{e}{-3}$\\
6 & 7 & $d=m-1$ & $-1.16$ & $-1.16$ & $-1.16$ & $2.3\mathrm{e}{-2}$ & $2.3\mathrm{e}{-2}$ & $2.3\mathrm{e}{-2}$\\
6 & 11 & $m=2d-1$ & $-1.19$ & $-1.15$ & $-1.06$ & $1.9\mathrm{e}{-2}$ & $2.5\mathrm{e}{-2}$ & $4.7\mathrm{e}{-2}$\\
6 & 13 & $m\ge2d+1$ & $-1.20$ & $-1.12$ & $-0.88$ & $1.8\mathrm{e}{-2}$ & $2.9\mathrm{e}{-2}$ & $1.3\mathrm{e}{-1}$\\
6 & 23 & $m\ge2d+1$ & $-1.21$ & $-1.13$ & $-1.02$ & $1.6\mathrm{e}{-2}$ & $2.7\mathrm{e}{-2}$ & $1.0\mathrm{e}{-1}$\\
\bottomrule
\end{tabular}
\end{table}

\section{Further techniques for the best generator}
\label{app:techniques}

The bounds of \S\ref{sec:gap} use one tool, the resultant of
$P_{\mathbf h}$ with $\Phi_m$. This appendix uses four others: an
integer evaluation at a rational representative of the generator, a
comparison of Mahler measures across generators, sumset growth
(Cauchy--Davenport), and Euclidean packing in the ideal lattice. We write $M(f)$ for the Mahler measure of
$f\in\Z[x]$ and use three standard facts: $M(fg)=M(f)M(g)$ and
$M(f)\le\|f\|_2$ (Landau); $\|f\|_1\le2^{\deg f}M(f)$; and, for
$F,G\in\Z[x]$, $|\Res(F,G)|\le M(F)^{\deg G}\|G\|_1^{\deg F}$, which
follows from $\Res(F,G)=\mathrm{lc}(F)^{\deg G}\prod_{F(\alpha)=0}G(\alpha)$.

\begin{theorem}[Rational representatives]
\label{thm:rr}
Let $s\not\equiv0$ with $g(s)<n$, and $k\ge1$ with $ks\not\equiv0\pmod m$. Then
\[
\varrho\big(\mathbf z(t^{ks})\big)\;\ge\;\min\Big(g(s)^k,\ \frac{n}{g(s)^{k(d-1)}}-d+1\Big).
\]
In particular $\varrho(\mathbf z(t^s))=g(s)$ whenever
$g(s)^{d-1}(g(s)+d-1)\le n$. If $n=\Phi_m(a)$ is prime and
$k=\lfloor(m-1)/d\rfloor$, then
$\varrho(\mathbf z(a^k))\ge a^k-d+1$, while $\varrho(\mathbf z(a))=a$.
\end{theorem}

\begin{proof}
Let $(x,y)$ be a primitive minimiser of $L_s$, so $t^s\equiv-x/y$ and
$|xy|=g(s)$. Put $X=(-x)^k$, $Y=y^k$; then $t^{ks}\equiv X/Y$ and
$\gcd(X,Y)=1$. Let $\mathbf g$ be a nonzero dual vector of
$\mathbf z(t^{ks})$. Multiplying $\sum_jg_jt^{ksj}\equiv0$ by $Y^{d-1}$
gives the integer congruence $W:=\sum_jg_jX^jY^{d-1-j}\equiv0\pmod n$.
If $W=0$, then $X/Y$ is a rational root of $P_{\mathbf g}$, so
$P_{\mathbf g}=(Yx-X)q$ with $q\in\Z[x]$ by Gauss's lemma. The lowest
nonzero coefficient of $P_{\mathbf g}$ is a multiple of $X$ and the
highest a multiple of $Y$, at different positions, so
$\varpi(\mathbf g)\ge|XY|=g(s)^k$. If $W\ne0$, then
$n\le|W|\le\|\mathbf g\|_1\max(|x|,|y|)^{k(d-1)}\le\|\mathbf
g\|_1\,g(s)^{k(d-1)}$ and $\varpi(\mathbf g)\ge\|\mathbf g\|_1-d+1$. The
equality statement uses $\varrho(\mathbf z(t^s))\le g(s)$. For
$n=\Phi_m(a)$: $g(1)\le a$ and $g(1)\ge n^{1/(m-1)}-1>a-1$, so $g(1)=a$,
and $n\,a^{-k(d-1)}>a^{m-1-k(d-1)}\ge a^{k}$ since $kd\le m-1$.
Finally $\varrho(\mathbf z(a))\le a$ by the dual vector $(a,-1,0,\dots,0)$,
and a dual vector with $\varpi(\mathbf h)<a$ has $|h_j|\le a-1$ for all
$j$, so $|P_{\mathbf h}(a)|\le a^d-1<a^{m-1}<n$; hence
$P_{\mathbf h}(a)=0$, and the lowest nonzero coefficient $h_i$ of
$P_{\mathbf h}$ satisfies $a\mid h_i$, which is impossible. So
$\varrho(\mathbf z(a))=a$.
\end{proof}

Theorem~\ref{thm:rr} covers \emph{all} dual vectors, not only those
with two nonzero entries. It shows that a generator with a bad pair of
adjacent coordinates is bad only through that pair, and that the worst
primes for the worst generator are close to optimal for the best one:
$a^{\lfloor(m-1)/d\rfloor}\approx n^{\lfloor(m-1)/d\rfloor/(m-1)}$, which
is of order $n^{1/d}$ when $d\mid m-1$, the largest possible order for
the shortest dual vector of any $d$-dimensional lattice rule. With
$A:=\min_sg(s)$ it gives $\max_c\varrho(\mathbf
z(t^c))\ge\max_k\min(A^k,nA^{-k(d-1)}-d+1)$, which is at least
$n^{1/(2d)}-d+1$ when $n^{1/(2(m-1))}\le A\le n^{1/d}$ (take
$k=\lfloor\ln n/(d\ln A)\rfloor$). It gives nothing when all
two-dimensional projections are good ($A>n^{1/d}$); the next theorem
has no such restriction.

\begin{theorem}[Best generator, via heights]
\label{thm:heights}
Let $m$ be an odd prime, $2\le d\le m-1$, and $n\equiv1\pmod m$ prime.
There is a generator $t$ of order $m$ such that every nonzero dual
vector of $\mathbf z(t)$ satisfies
\[
\|\mathbf h\|_1\;\ge\;X_n:=\big(n\,2^{-(d-1)^2}\big)^{1/(3(d-1))}.
\]
Consequently $\max_t\varrho(\mathbf z(t))\ge X_n-d+1$ and, for this
generator, $e^2(P(\mathbf z(t));\Hk)\le c_{d,\alpha}\ell_n^{d-1}(X_n-d+1)^{-\alpha}
=O(n^{-\alpha/(3(d-1))}(\log n)^{d-1})$, and the three rules of
Theorem~\ref{thm:sobolev} have squared error
$O(n^{-2/(3(d-1))}(\log n)^{2d})$ in $\Hs$.
\end{theorem}

\begin{proof}
Suppose every $s\in\Z_m\setminus\{0\}$ has a nonzero dual vector
$\mathbf h_s$ of $\mathbf z(t^s)$ with $\|\mathbf h_s\|_1<X$, where
$X\le X_n<n$. $P_{\mathbf h_s}$ is not constant and its content is
smaller than $n$, so it has an irreducible factor $f_s\in\Z[x]$ of
degree $e_s\in[1,d-1]$ with $f_s(t^s)\equiv0\pmod n$, and
$M_s:=M(f_s)\le M(P_{\mathbf h_s})\le\|\mathbf h_s\|_2<X$. Moreover
$M_s>1$: by Kronecker's theorem $M_s=1$ would make $f_s$ equal to $x$
or cyclotomic, and $\Phi_k(t^s)\equiv0$ forces $k=m$, of degree
$m-1>d-1$.

Choose $s^\ast$ maximising $M_s$ and, among maximisers, minimising
$e_s$; write $f=f_{s^\ast}$, $e=e_{s^\ast}$, $M=M_{s^\ast}$, and let
$\theta$ be a root of $f$. Let $F\in\Z[y]$ be the primitive minimal
polynomial of $\theta^2$ and $r:=[\mathbb Q(\theta):\mathbb
Q(\theta^2)]\in\{1,2\}$, so $\deg F=e/r$. The polynomial
$R(y):=\Res_x(f(x),y-x^2)=\pm\mathrm{lc}(f)^2\prod_i(y-\theta_i^2)$ has
integer coefficients and equals $c\,F^r$ with $c\in\Z$. For the
absolute Weil height, $M(\alpha)=H(\alpha)^{\deg\alpha}$ and
$H(\theta^2)=H(\theta)^2$, so $M(F)=M^{2/r}$ and, as $M(R)=M^2$,
$c=\pm1$. Since $f(x)$ and $y-x^2$ have the common root $x=t^{s^\ast}$
modulo $n$ at $y=t^{2s^\ast}$, $R(t^{2s^\ast})\equiv0$, hence
$F(t^{2s^\ast})\equiv0\pmod n$.

Now $2s^\ast\not\equiv0$, so by assumption there is $f_2:=f_{2s^\ast}$
with $f_2(t^{2s^\ast})\equiv0$, $M(f_2)\le M$, and $\deg f_2\ge e$ if
$M(f_2)=M$. If $F=\pm f_2$ and $r=1$, then $M(f_2)=M^2>M$; if
$F=\pm f_2$ and $r=2$, then $M(f_2)=M$ with $\deg f_2=e/2<e$. Both
contradict the choice of $s^\ast$. So $F$ and $f_2$ are distinct
irreducible polynomials with a common root modulo $n$, and
$\Res(F,f_2)$ is a nonzero multiple of $n$:
\[
n\le|\Res(F,f_2)|\le M(F)^{\deg f_2}\,\|f_2\|_1^{\deg F}
\le M^{2(d-1)}\big(2^{d-1}M\big)^{d-1}=2^{(d-1)^2}M^{3(d-1)} .
\]
Hence $X>M\ge X_n$, a contradiction. The consequences follow from
$\varpi(\mathbf h)\ge\|\mathbf h\|_1-d+1$, Lemma~\ref{lem:fom} and
Theorem~\ref{thm:sobolev}.
\end{proof}

The exponent $1/(3(d-1))$ does not depend on $m$. It exceeds the
uniform exponent $1/(m-1)$ of Lemma~\ref{lem:gap} when $m\ge3d-1$, so
$m$ can be taken large, with a large and diverse pool, without
degrading the guarantee for the best generator. The proof compares
generators $t^s$ and $t^{2s}$ only; in the experiments below the best
generator attains the exponent $1/d$.

\paragraph{A universal comparison of the best and the worst generator.}
The next statement refines Theorem~\ref{thm:heights}: it keeps track of
the degree of the obstruction and has no exceptional primes and no
asymptotic parameter. Write $\lambda(t)$ for the smallest $\ell_1$-norm
of a nonzero dual vector of $\mathbf z(t)$, $\mu(s)$ for the smallest
sup-norm of a nonzero vector of $L_s$ (so $\mu(0)=1$, and
$\mu(s)\ge\frac12n^{1/(m-1)}$ for $s\ne0$ by Lemma~\ref{lem:gap}),
$\lambda_{\mathrm w}:=\min_t\lambda(t)$ and
$\lambda_{\mathrm b}:=\max_t\lambda(t)$ over the pool, so that
$\varrho(\mathbf z(t))\ge\lambda(t)-d+1$.

\begin{theorem}[Doubling a generator]
\label{thm:doubling}
Let $m$ be an odd prime, $2\le d\le m-1$, $n\equiv1\pmod m$ prime, and
$t_0$ of order $m$. Let $f\in\Z[x]$ be irreducible of degree
$e\in[1,d-1]$ with $f(t_0)\equiv0\pmod n$, and $M:=M(f)$. Then there is
an integer $0\le J\le\log_2e$ such that every nonzero dual vector
$\mathbf g$ of $\mathbf z(\sigma)$, $\sigma:=t_0^{2^{J+1}}$, satisfies
\[
\|\mathbf g\|_1\;\ge\;\min\Big(M^2,\ \big(n\,M^{-2(d-1)}\big)^{1/e}\Big).
\]
\end{theorem}

\begin{proof}
If $f$ is an even polynomial, $f(x)=f_1(x^2)$, then $f_1$ is
irreducible, $f_1(t_0^2)\equiv0$, $M(f_1)=M$ and $\deg f_1=e/2$. Repeat
until the polynomial $f_J$ (for the generator $t_J:=t_0^{2^J}$, of
degree $e':=e/2^J$) is not even; a polynomial of degree one is never
even. Let $\theta$ be a root of $f_J$. As $f_J$ is irreducible and
neither even nor odd, $-\theta$ is not a conjugate of $\theta$, so
$\theta^2$ has degree $e'$, and its primitive minimal polynomial $F$
satisfies $M(F)=M^2$ and $F(t_J^2)\equiv0\pmod n$, as in the proof of
Theorem~\ref{thm:heights}. Let $\mathbf g$ be a nonzero dual vector of
$\mathbf z(t_J^2)$. If $F\mid P_{\mathbf g}$, then
$\|\mathbf g\|_1\ge M(P_{\mathbf g})\ge M(F)=M^2$. Otherwise
$\Res(F,P_{\mathbf g})$ is a nonzero multiple of $n$, and
$n\le M(F)^{\deg P_{\mathbf g}}\|\mathbf g\|_1^{e'}\le
M^{2(d-1)}\|\mathbf g\|_1^{e'}$; use $e'\le e$.
\end{proof}

\begin{corollary}[Best against worst]
\label{cor:square}
For every prime $n\equiv1\pmod m$, with $\mu_\ast:=\min_{s\ne0}\mu(s)$:
\begin{enumerate}
\item[(a)] $\displaystyle\lambda_{\mathrm b}\;\ge\;\min\Big(\frac{\lambda_{\mathrm w}^2}{4^{d-1}},\ \frac{n^{1/(d-1)}}{\lambda_{\mathrm w}^2}\Big)$.
\item[(b)] If the shortest dual vector of the worst generator $t$ has an
irreducible factor of degree $e$ vanishing at $t$ modulo $n$, then
$\lambda_{\mathrm b}\ge\min\big((n/m^e)^{2/(m-1)},\,n^{1/(e+2d-2)}\big)$.
\item[(c)] $\lambda_{\mathrm b}\ge\min\big(\mu_\ast^2,\,n\,\mu_\ast^{-2(d-1)}\big)$.
In particular, if $\mu_\ast\le n^{1/(2d)}$, then
$\lambda_{\mathrm b}\ge\mu_\ast^2\ge\frac14n^{2/(m-1)}$.
\end{enumerate}
\end{corollary}

\begin{proof}
Let $t$ be a worst generator, $\mathbf h$ its shortest dual vector and
$f$ an irreducible factor of $P_{\mathbf h}$ with $f(t)\equiv0$, of
degree $e$. Then $M=M(f)\le\|\mathbf h\|_2\le\lambda_{\mathrm w}$, and
$f$ is itself a dual vector, so
$\lambda_{\mathrm w}\le\|f\|_1\le2^{e}M$. (a) Insert
$\lambda_{\mathrm w}/2^{d-1}\le M\le\lambda_{\mathrm w}$ and
$e\le d-1$ in Theorem~\ref{thm:doubling}; if
$n<\lambda_{\mathrm w}^{2(d-1)}$ the claim is trivial. (b) Since
$\lambda_{\mathrm b}\ge\lambda_{\mathrm w}\ge M$,
$\lambda_{\mathrm b}\ge\max\{M,\min(M^2,(nM^{-2(d-1)})^{1/e})\}\ge
\min(M^2,n^{1/(e+2d-2)})$, by distinguishing $M\ge n^{1/(e+2d-2)}$ and
$M<n^{1/(e+2d-2)}$. Moreover $n$ divides
$\Res(f,\Phi_m)=\mathrm{lc}(f)^{m-1}\prod_i\Phi_m(\theta_i)\ne0$, which
is at most $m^eM^{m-1}$ in absolute value. (c) Let $s$ attain $\mu_\ast$
with $(x_0,y)\in L_s$, and apply Theorem~\ref{thm:doubling} to
$t_0=t^s$, $f=yx+x_0$, $e=1$, $M=\mu_\ast$; recall
$\mu_\ast\ge\frac12n^{1/(m-1)}$.
\end{proof}

Part (a) is a dichotomy that holds at every prime: either the best
generator is at least the square of the worst, up to the factor
$4^{d-1}$, or $\lambda_{\mathrm b}\lambda_{\mathrm w}^2\ge n^{1/(d-1)}$.
Part (b) identifies what each value of $m$ buys. At the uniform level
$M\approx n^{1/(m-1)}$ the bound exceeds the uniform order exactly when
$e+2d-2<m-1$, that is, when
\[
m\;\ge\;2d+e .
\]
So $m\ge2d+1$ is precisely the condition under which the pool defeats
obstructions of degree one, which are the bad pairs of coordinates;
$m\ge2d+2$ also defeats quadratic obstructions; and $m\ge3d-1$ defeats
all of them, which is Theorem~\ref{thm:heights}. Part (c) makes the
case $e=1$ explicit: for $m\ge2d+1$ the interval
$[\frac12n^{1/(m-1)},n^{1/(2d)}]$ is nonempty, and whenever \emph{any}
pair of coordinates of \emph{any} generator has a dual vector in it, the
best generator has all dual vectors of length at least
$\frac14n^{2/(m-1)}$; for $m=2d+1$ this is $\frac14n^{1/d}$, the largest
possible order. What remains open for $2d+1\le m\le3d-2$ is the case in
which the worst generator is bad through an irreducible obstruction of
degree $e>m-2d$.

In a check over 152 primes with
$(m,d)\in\{(7,3),(11,3),(13,3),(11,4),(13,4),(11,5),(13,5)\}$,
Theorem~\ref{thm:doubling} holds for the obstruction of every generator
and Corollary~\ref{cor:square}(a),(c) hold at every prime. The smallest
observed value of $\ln\lambda_{\mathrm b}/\ln n$ is $0.329$, $0.333$,
$0.314$ for $d=3$, $0.247$, $0.244$ for $d=4$ and $0.247$, $0.179$ for
$d=5$, while $\ln\lambda_{\mathrm w}/\ln n$ comes within $0.01$--$0.07$
of the uniform value $1/(m-1)$.

\paragraph{Sumset growth and the number of bad generators.} The
theorems above produce one good generator. A growth argument counts
them. With $\mu$ as above, let $\mathfrak B(X):=\{s\in\Z_m:\mu(s)<X\}$, the residues
whose two-dimensional lattice $(1,t^s)$ has a dual vector shorter than
$X$.

\begin{theorem}[Sumset growth]
\label{thm:growth}
Let $m$ be an odd prime and $n\equiv1\pmod m$ prime.
(a) $\mathfrak B(X)+\mathfrak B(X')\subseteq\mathfrak B(XX')$ for
$X,X'\le n$.
(b) $\mathfrak B\big((n/2)^{1/3}\big)\ne\Z_m$.
(c) For every integer $k\ge1$ and $1<X\le(n/2)^{1/(3k)}$,
\[
\#\{s\ne0:\mu(s)<X\}\;\le\;\frac{m-3}{k}.
\]
(d) Consequently, for $2\le d\le m-1$, at most $(d-1)(m-3)/k$ of the
$m-1$ generators $t^c$ have a pair of coordinates whose two-dimensional
projection has a dual vector of sup-norm below $(n/2)^{1/(3k)}$. In
particular at least two generators have all pairs at level
$(n/2)^{1/(3(d-1))}$, and at least half of the pool at level
$(n/2)^{1/(6(d-1))}$.
\end{theorem}

\begin{proof}
(a) A vector of $L_s$ with sup-norm below $n$ has both entries nonzero.
If $(x,y)\in L_s$ and $(x',y')\in L_{s'}$, then $x\equiv-yt^s$ and
$x'\equiv-y't^{s'}$ give $(xx',-yy')\in L_{s+s'}$, a nonzero vector of
sup-norm at most the product of the two.

(b) Suppose every $s$ has a primitive $(x_s,y_s)\in L_s$ with sup-norm
below $Y:=(n/2)^{1/3}$, and put $r_s:=-x_s/y_s\in\mathbb Q^\times$, so
$r_s\equiv t^s\pmod n$ and $r_0=1$. For all $s,s'$, the integer
$x_sx_{s'}y_{s+s'}+x_{s+s'}y_sy_{s'}$ is divisible by $n$ and smaller
than $2Y^3\le n$ in absolute value, so it vanishes and
$r_{s+s'}=r_sr_{s'}$. Thus $s\mapsto r_s$ is a homomorphism
$\Z_m\to\mathbb Q^\times$; as $\mathbb Q^\times$ has no element of odd
order $m$, $r_s=1$ and $t^s\equiv1$ for all $s$, which is false.

(c) By (a), the $k$-fold sumset satisfies
$k\,\mathfrak B(X)\subseteq\mathfrak B(X^k)\subseteq\mathfrak
B((n/2)^{1/3})$. By (b) and the symmetry $\mu(s)=\mu(-s)$, the latter
omits at least two residues. The Cauchy--Davenport inequality
$|kA|\ge\min(m,k|A|-k+1)$ then gives $k|\mathfrak B(X)|-k+1\le m-2$,
and $0\in\mathfrak B(X)$.

(d) The projection of $P(\mathbf z(t^c))$ on coordinates $i<j$ is the
lattice $(1,t^{c(j-i)})$, so $t^c$ has a bad pair iff
$c\in\{s\,\delta^{-1}:s\in\mathfrak B(X)\setminus0,\ 1\le\delta\le d-1\}$.
\end{proof}

Part (c) is close to sharp: at $n=\Phi_m(a)$ the vectors
$(a^j,-1)\in L_j$ show that the left side is at least
$2\,\#\{j\ge1:a^j<X\}\approx\frac23(m-1)/k$. In a check over
$9{,}304$ triples $(n,m,k)$ with $m\le31$ the bound always holds, and at
$n=2^{31}-1$, $m=31$, the counts for $k=1,2,3,4$ are $18,8,6,4$ against
the bounds $28,14,9,7$. The argument uses that the obstruction of a
bad pair is a rational number, so that obstructions of different
generators can be multiplied at no cost in degree. For a dual vector
with three or more nonzero entries the obstruction is an algebraic
number $\theta_s$ of degree up to $d-1$, and $\theta_s\theta_{s'}$ has
degree up to $(d-1)^2$, so it is no longer the root of a dual vector in
dimension $d$; only the powers $\theta_s^k$ keep the degree, which is
what Theorem~\ref{thm:heights} uses. This is why the exponents for the
full figure of merit stop at $\max\{1/(m-1),1/(3(d-1))\}$: for
$2d+1\le m\le3d-2$ we have no improvement over the uniform exponent for
any generator, although Table~\ref{tab:best} and the experiments above
suggest that the best generator attains about $n^{1/d}$.

\paragraph{Bad pairs and the choice of $m$.} Fix a level and let
$\mathfrak B\subseteq\Z_m\setminus\{0\}$ be the symmetric set of
residues $s$ whose two-dimensional lattice $(1,t^s)$ is bad at that
level, with $b:=|\mathfrak B|/2$ classes $\pm s$. A pair of coordinates
$i<j$ of the generator $t^c$ is bad iff $c(j-i)\in\mathfrak B$, so $t^c$
has $\beta(c):=\sum_{\delta=1}^{d-1}(d-\delta)\,\mathbf 1[c\delta\in\mathfrak B]$
bad pairs out of $\binom d2$.

\begin{proposition}[Number of bad pairs]
\label{prop:badpairs}
(a) $\sum_{c\ne0}\beta(c)=b\,d(d-1)$, so some generator has at most
$b\,d(d-1)/(m-1)$ bad pairs.
(b) If $b=1$, then $\max_c\beta(c)=d-1$ and
$\min_c\beta(c)=\max(0,2d-m)$.
(c) At every admissible prime and for every integer $k\ge1$, at level
$(n/2)^{1/(3k)}$ (sup-norm of the shortest dual vector of the pair) we
have $b\le(m-3)/(2k)$, so the best generator has fewer than
$\binom d2/k$ bad pairs.
(d) For $N\ge4$ and $1\le B\le N-1$, at all but at most
$9(m-1)B(1+\ln B)$ primes $n\in\mathcal P_N$ no generator has any pair
with two-dimensional figure of merit at most $B$.
\end{proposition}

\begin{proof}
(a) For each $\delta$, $c\mapsto c\delta$ is a bijection of
$\Z_m\setminus\{0\}$, so $\sum_c\beta(c)=|\mathfrak
B|\sum_\delta(d-\delta)$. (b) Let $\mathfrak B=\{\pm s\}$ and
$\delta_0\in[1,\frac{m-1}2]$ with $c\,\delta_0\equiv\pm s$; every
$\delta_0$ occurs for some $c$. The bad distances are $\delta_0$ and
$m-\delta_0$, when they are at most $d-1$, so
$\beta(c)=(d-\delta_0)^++(d-m+\delta_0)^+$. This equals $d-1$ at
$\delta_0=1$ and is never larger; it equals $2d-m$ for
$\delta_0\ge m-d$ when $m\le2d-1$, is larger for smaller $\delta_0$, and
vanishes for $\delta_0\ge d$, which is possible iff $m\ge2d+1$.
(c) is Theorem~\ref{thm:growth}(c) with (a). (d) is
Theorem~\ref{thm:generic} in dimension two, since a bad pair gives a
dual vector with two nonzero entries.
\end{proof}

Part (b) is the trade-off behind the design rule ``$m$ as small as
possible'': when one class of residues is bad, the best generator has
$d-1$ bad pairs for $m=d+1$ (the same as every other generator), one
bad pair for $m=2d-1$ (the two extreme coordinates), and none for
$m\ge2d+1$, while the worst generator always has $d-1$. Part (d) says
that at generic primes there are no bad pairs for any $m\ge d+1$: with
$B=\varepsilon N/(9(m-1)^2(1+\ln N)^2)$, every pair of every generator
has figure of merit above $B$, the optimal order up to one logarithm.
We checked (b) at nine primes $n=\Phi_m(a)$, for instance
$(m,d)=(7,4)$: best $1$, worst $3$; $(11,7)$: best $3$, worst $6$;
$(11,4)$: best $0$, worst $3$.

\paragraph{Euclidean packing and isotropic spaces.} For $s>d/2$ let
$\mathcal H^{\mathrm{iso}}_{d,s}$ be the RKHS of periodic functions with
kernel $\sum_{\mathbf h\in\Z^d}(1+\|\mathbf h\|_2^2)^{-s}\ee{\mathbf
h\cdot(\mathbf x-\mathbf y)}$, the periodic Sobolev space of isotropic
smoothness $s$ (the native space of periodised Mat\'ern-type kernels).

\begin{theorem}[Isotropic smoothness]
\label{thm:iso}
For every prime $n\equiv1\pmod m$ and every $t$ of order $m$, every
nonzero dual vector has $\|\mathbf h\|_2\ge\rho_n:=(n/\sqrt
e)^{1/(m-1)}$, and
\[
2\big(1+d\,n^{2/d}\big)^{-s}\;\le\;
e^2\big(P(\mathbf z(t));\mathcal H^{\mathrm{iso}}_{d,s}\big)\;\le\;
\frac{5^d}{1-2^{d-2s}}\,\rho_n^{-2s} .
\]
For $d=m-1$ the two sides have the same order $n^{-2s/d}$, which is
the optimal order for any $n$-point rule in this space; in that case
the dual lattice is the prime ideal $(n,\zeta_m-t)$ of $\Z[\zeta_m]$ in
the power basis.
\end{theorem}

\begin{proof}
By Lemma~\ref{lem:resultant}, AM--GM and Parseval for the length-$m$
DFT, $n^2\le|R(\mathbf h)|^2=\prod_{k=1}^{m-1}|P_{\mathbf h}(\zeta^k)|^2
\le\big(\frac{m}{m-1}\big)^{m-1}\|\mathbf h\|_2^{2(m-1)}\le e\,\|\mathbf
h\|_2^{2(m-1)}$. Dual vectors are therefore $\rho_n$-separated, and a
ball of radius $r$ contains at most $(1+2r/\rho_n)^d$ of them. The
shell $\rho_n2^k\le\|\mathbf h\|_2<\rho_n2^{k+1}$ contains at most
$(5\cdot2^k)^d$ dual vectors, each of weight at most
$(\rho_n2^k)^{-2s}$; sum over $k\ge0$. The lower bound keeps
$\pm\mathbf h$ for a dual vector with $\|\mathbf h\|_\infty\le n^{1/d}$,
which exists by Minkowski's theorem. For $d=m-1$,
$\rho_n\ge e^{-1/(2d)}n^{1/d}$. The lower bound $n^{-s/d}$ for the
error of arbitrary rules is classical \citep{novak2008tractability}.
\end{proof}

So the choice $m=d+1$, for which the pool is degenerate
(Theorem~\ref{thm:pool}(a)) and the mixed-smoothness exponent is weak,
is rate-optimal for isotropic smoothness at every prime and for every
generator. Combined with Theorem~\ref{thm:heights}, for any $m$ the
best generator has
$e^2(\mathcal H^{\mathrm{iso}}_{d,s})=O(n^{-2s/(3(d-1))})$.

\paragraph{Numerical evidence.} Theorem~\ref{thm:rr} was checked on
$15{,}688$ triples $(n,s,k)$ with
$(m,d)\in\{(5,3),(7,3),(7,4),\allowbreak(11,3),(11,4),\allowbreak(13,3),(13,4)\}$, and the
equality $\varrho=g(s)$ in all $140$ cases where its hypothesis holds.
Table~\ref{tab:best} compares the best and worst generator at primes
$n=\Phi_m(\pm a)$. For Theorem~\ref{thm:heights} we computed the
shortest dual vector of every generator at 40 primes for each of
$(m,d)\in\{(11,3),(13,3),\allowbreak(17,3),(13,4),(17,4)\}$: the bound holds, and
the smallest observed value of $\ln(\max_t\min_{\mathbf h}\|\mathbf
h\|_1)/\ln n$ is $0.335$, $0.340$, $0.348$ for $d=3$ and $0.278$,
$0.283$ for $d=4$, that is, about $1/d$, against the proven
$1/(3(d-1))$ and the uniform $1/(m-1)$.

\begin{table}[h]
\centering
\small
\caption{Figure of merit of the worst and best generator at primes
$n=\Phi_m(a)$ or $n=(a^m+1)/(a+1)$, and the bound of
Theorem~\ref{thm:rr} with $k=\lfloor(m-1)/d\rfloor$.}
\label{tab:best}
\begin{tabular}{@{}rrrrrrrr@{}}
\toprule
$m$ & $d$ & $n$ & $a$ & worst $\varrho$ & best $\varrho$ & $a^k-d+1$ & $n^{1/d}$\\
\midrule
7 & 3 & 19531 & 5 & 5 & 25 & 23 & 26.9\\
7 & 3 & 55987 & 6 & 6 & 36 & 34 & 38.3\\
11 & 3 & 683 & 2 & 2 & 8 & 6 & 8.8\\
13 & 3 & 8191 & 2 & 2 & 16 & 14 & 20.2\\
13 & 4 & 8191 & 2 & 2 & 8 & 5 & 9.5\\
17 & 4 & 131071 & 2 & 2 & 16 & 13 & 19.0\\
\bottomrule
\end{tabular}
\end{table}

\section{Proofs for Sections~\ref{sec:avg} and~\ref{sec:sobrate}}
\label{app:match}

\begin{proofof}{Theorem~\ref{thm:avg}}
For $\mathbf h\ne\mathbf 0$ and $n\in\mathcal P_N$ let $N_{\mathbf
h}(n):=\#\{t\in T_n:\mathbf h\cdot\mathbf z(t)\equiv0\pmod n\}$. As in
the proof of Theorem~\ref{thm:bestgeneric}, $n^{N_{\mathbf h}(n)}$
divides $R(\mathbf h)$, which is a nonzero integer because $d\le m-1$,
and $|R(\mathbf h)|\le\|\mathbf h\|_1^{m-1}$. The primes are distinct
and at least $N$, so
$\sum_{n\in\mathcal P_N}N_{\mathbf h}(n)\le(m-1)\ln\|\mathbf h\|_1/\ln N$.
By $(\sum_ia_i)^\lambda\le\sum_ia_i^\lambda$ and an exchange of sums,
\[
\sum_{n\in\mathcal P_N}\sum_{t\in T_n}e^2_{\alpha,\boldsymbol\gamma}(n,t)^\lambda
\le\sum_{\mathbf h\ne\mathbf 0}r_{\alpha,\boldsymbol\gamma}(\mathbf h)^\lambda\sum_{n\in\mathcal P_N}N_{\mathbf h}(n)
\le\frac{(m-1)\,S_\lambda}{\ln N},
\]
which is (a). For (b) apply Markov's inequality over $n\in\mathcal
P_N$ to $\min_te^{2\lambda}\le\frac1{m-1}\sum_te^{2\lambda}$ and to
$\max_te^{2\lambda}\le\sum_te^{2\lambda}$.
\end{proofof}

\begin{proofof}{Theorem~\ref{thm:lograte}}
(a) If $\mathbf h\in C_n$ with $n<2N$ then $|h_j|<N$ and
$\|\mathbf h\|_1\le dN$. With $N_{\mathbf h}(n)$ as in the proof of
Theorem~\ref{thm:avg},
$\sum_{n,t}\mathcal R(n,t)\le\sum_{|h_j|<N}r_1(\mathbf h)\sum_nN_{\mathbf h}(n)
\le\frac{(m-1)\ln(dN)}{\ln N}\sum_{|h_j|<N}r_1(\mathbf h)$, and
$\sum_{|h|<N}\max(1,|h|)^{-1}\le3+2\ln N$; divide by $(m-1)\pi_N$.
(b) Write $\mathbf h=\mathbf a+n\mathbf q$ with $\mathbf a\in C_n$;
$\mathbf h$ is dual iff $\mathbf a$ is. For $0<|a|<n/2$ and $q\ne0$,
$|a+nq|\ge n|q|/2$, so
$\sum_{q\ne0}|a+nq|^{-\alpha}\le2\zeta(\alpha)(2/n)^\alpha\le2\zeta(\alpha)|a|^{-\alpha}$;
for $a=0$ the sum is $2\zeta(\alpha)n^{-\alpha}$. Hence the dual vectors
with $\mathbf a\ne\mathbf 0$ contribute at most
$(1+2\zeta(\alpha))^d\sum_{\mathbf a}r_\alpha(\mathbf a)$, and
$\sum_{\mathbf a}r_1(\mathbf a)^\alpha\le(\sum_{\mathbf a}r_1(\mathbf
a))^\alpha$ because $\alpha\ge1$; those with $\mathbf a=\mathbf 0$
contribute $(1+2\zeta(\alpha)n^{-\alpha})^d-1$.
(c) Markov's inequality over $n$, applied to $\min_t\mathcal R$ and to
$\max_t\mathcal R$ as in Theorem~\ref{thm:avg}(b), then (b).
\end{proofof}

Numerically, (a) and (b) of Theorem~\ref{thm:lograte} hold at all
589 primes tested for six pairs $(m,d)$, and
$\mathcal R\,n/(\ln n)^d$ is nearly constant across primes and
generators (for $d=4$, $m=7$: median $18.7$, maximum $20.2$); see also
Table~\ref{tab:modavg}. At these sizes $\mathcal R>1$ for $d\ge4$, so
the bound is informative only for much larger $n$, as is the classical
one. Theorem~\ref{thm:avg}(a) was also checked directly at five
configurations; its constant is pessimistic by two to three orders of
magnitude at $N\le3000$.

\begin{proofof}{Lemma~\ref{lem:discform}}
Let $k(t,x):=\mathbf 1[x>t]-(1-t)$. For $x,y\in[0,1]$,
$\int_0^1k(t,x)k(t,y)\,dt=\min(x,y)-x-y+\frac{x^2+y^2}2+\frac13$, and
expanding $B_2$ shows that this equals
$\eta(x,y)=\frac12B_2(|x-y|)+B_1(x)B_1(y)$. By Fubini,
$\int\delta_u^2=\frac1{n^2}\sum_{i,l}\prod_{j\in u}\int_0^1k(t_j,x_{ij})k(t_j,x_{lj})\,dt_j=E_u(P)$.
Expanding the product in $\delta_u$,
\[
\delta_u(\mathbf t)=\sum_{v\subseteq u}(-1)^{|u\setminus v|}\prod_{j\in u\setminus v}(1-t_j)
\Big(\Delta_v(\mathbf t_v)+\prod_{j\in v}(1-t_j)\Big),
\]
where $\Delta_v(\mathbf t_v):=\frac1n\#\{i:x_{ij}>t_j\ \forall j\in v\}-\prod_{j\in v}(1-t_j)$
is the local discrepancy of $P_v$ on the box $\prod_{j\in v}(t_j,1)$,
and $\Delta_\emptyset:=0$. The volume terms add up to
$\prod_{j\in u}(1-t_j)\sum_{v\subseteq u}(-1)^{|u\setminus v|}=0$. The
box $\prod_j(t_j,1)$ is the increasing union of the boxes
$\prod_j[t_j+\epsilon,1)$, so $|\Delta_v|\le D(P_v)$, and
$0\le1-t_j\le1$.
\end{proofof}

\begin{proofof}{Theorem~\ref{thm:sobrate}}
\emph{Unshifted rule.} The Erd\H{o}s--Tur\'an--Koksma inequality
(\citealp[p.~15]{drmota1997sequences}; see also
\citealp[Ch.~2]{kuipers1974uniform}) states that for every set
$P'\subset[0,1)^k$ of $n$ points and every integer $H\ge1$,
\[
D(P')\le\Big(\frac32\Big)^k\Big(\frac2{H+1}+\sum_{0<\|\mathbf h\|_\infty\le H}r_1(\mathbf h)\,
\Big|\frac1n\sum_{\mathbf x\in P'}\ee{\mathbf h\cdot\mathbf x}\Big|\Big).
\]
For $P'=P_v$, the projection of $P(\mathbf z)$, the exponential sum is
$\mathbf 1[\mathbf h\cdot\mathbf z_v\equiv0\pmod n]$. Take
$H=\frac{n-1}2$, so that $\|\mathbf h\|_\infty\le H$ means
$\mathbf h\in C_n^{v}$. A dual vector of $\mathbf z_v$ in $C_n^v$,
padded with zeros, is an element of $C_n\cap\Lperp(\mathbf z)$ with
support in $v$, so $D(P_v)\le(\frac32)^{|v|}\big(\frac4{n+1}+\mathcal R\big)$.
By Lemma~\ref{lem:discform},
$E_u(P)\le\big(\sum_{\emptyset\ne v\subseteq u}(\frac32)^{|v|}\big)^2\big(\frac4{n+1}+\mathcal R\big)^2$,
the inner sum is $(\frac52)^{|u|}-1$, and \eqref{eq:sob-wce} gives the
claim.

\emph{Shift-averaged and tent rules.} With the notation of
Appendix~\ref{app:unshifted}, $D_u=\sum_{\mathbf a\in\Lperp_u}\tilde
r(\mathbf a)$, where $\Lperp_u$ is the set of dual vectors of
$\mathbf z_u$ in $\mathcal I^u=C_n^u$. The term $\mathbf a=\mathbf 0$ is
$(6n^2)^{-|u|}\le(6n^2)^{-1}$. For $\mathbf a\ne\mathbf 0$ we have
$\tilde r_1(a_j)\le\frac3{16}a_j^{-2}\le r_1(a_j)^2$ if $a_j\ne0$ and
$\tilde r_1(0)=(6n^2)^{-1}\le1$, so $\tilde r(\mathbf a)\le r_1(\mathbf
a)^2$, where $\mathbf a$, padded with zeros, is an element of
$C_n\cap\Lperp(\mathbf z)\setminus\{\mathbf 0\}$. Hence
$D_u\le(6n^2)^{-1}+\sum r_1(\mathbf a)^2\le(6n^2)^{-1}+\mathcal R^2\le
\big(\mathcal R+(\sqrt6\,n)^{-1}\big)^2$. Lemma~\ref{lem:sob-forms}
gives $e^{\mathrm{sh}}(P)^2=\sum_u\gamma_uD_u$ and, since
$N(\mathbf h)\le2^{|u|}$, $e^2(\varphi(P))\le\sum_u2^{|u|}\gamma_uD_u$.
\end{proofof}

Numerically, for $140$ subgroup lattices with
$(m,d)\in\{(5,2),(5,3),(7,3),(7,4),(11,4),(11,5)\}$ and
$300\le n\le4500$, all three bounds of Theorem~\ref{thm:sobrate} hold
(the exact error is at most $0.5\%$ of the bound, so the constants are
pessimistic), and for the best generator $e\,n/(\ln n)^d$ stays in a
band of width at most a factor $4.1$ for each $(m,d)$.

\begin{proofof}{Corollary~\ref{cor:sobrate}}
(a) By Theorem~\ref{thm:lograte}(a), the mean of $\mathcal R(n,t)$ over
the $(m-1)\pi_N$ pairs is at most $\Psi_N$. By Markov's inequality over
$n\in\mathcal P_N$, applied to
$\min_t\mathcal R\le\frac1{m-1}\sum_t\mathcal R$ and to
$\max_t\mathcal R\le\sum_t\mathcal R$, all but $\varepsilon\pi_N$
primes have $\min_t\mathcal R\le\Psi_N/\varepsilon$, and all but
$\varepsilon\pi_N$ have $\max_t\mathcal R\le(m-1)\Psi_N/\varepsilon$.
Apply Theorem~\ref{thm:sobrate}. The asymptotics use
$\pi_N\ln N=(1+o(1))N/(m-1)$, $\ln(dN)\le(1+o(1))\ln n$ and
$(3+2\ln N)/(2\ln N)\to1$.
(b) Let $\mathbf z$ be uniform on $\{1,\dots,n-1\}^d$. A vector
$\mathbf 0\ne\mathbf h\in C_n$ has some $h_j\not\equiv0$, and given the
other coordinates of $\mathbf z$ at most one $z_j$ solves
$\mathbf h\cdot\mathbf z\equiv0$, so
$\Pr[\mathbf h\in\Lperp(\mathbf z)]\le\frac1{n-1}$ and
$\mathbb E\,\mathcal R\le\frac1{n-1}\sum_{\mathbf h\in C_n}r_1(\mathbf h)\le\frac{(3+2\ln n)^d}{n-1}$.
\end{proofof}

\section{Proofs for Section~\ref{sec:sobolev}}
\label{app:unshifted}

\subsection{Proof of Lemma~\ref{lem:sob-forms}}
For (i), \citet[Lemma~5.4]{dick2013high} show that the shift-invariant
kernel of $\Hs$ is $K^{\mathrm{sh}}(\mathbf x,\mathbf
y)=\sum_u\gamma_u\prod_{j\in u}B_2(\{x_j-y_j\})$, and
$e^{\mathrm{sh}}(P)^2=-1+\frac1{n^2}\sum_{i,l}K^{\mathrm{sh}}(\mathbf
x_i,\mathbf x_l)$ \citep[Thm.~5.3, Lemma~5.5]{dick2013high}. Inserting
$B_2(\{x\})=\sum_{h\ne0}\ee{hx}/(2\pi^2h^2)$ and summing over the lattice
gives (i). For (ii), use
$\sum_{k\ge1}\cos(k\theta)/k^2=\frac{\pi^2}{6}-\frac{\pi\theta}{2}+\frac{\theta^2}{4}$,
$\theta\in[0,2\pi]$. With $\theta_\pm=\pi|x\mp y|$ (and
$\theta_-:=\pi(x+y)$ for the sum),
\[
\sum_{k\ge1}\frac{2\cos(\pi kx)\cos(\pi ky)}{\pi^2k^2}=\frac1{\pi^2}\sum_{\pm}\Big(\frac{\pi^2}6-\frac{\pi\theta_\pm}2+\frac{\theta_\pm^2}4\Big)
=\frac13-\frac{|x-y|+x+y}{2}+\frac{x^2+y^2}{2},
\]
which equals $\frac12B_2(|x-y|)+(x-\frac12)(y-\frac12)$. Next,
$\cos(\pi k(1-|2x-1|))=(-1)^k\cos(\pi k(2x-1))=\cos(2\pi kx)$. Hence
$\eta(\varphi(x),\varphi(y))=\sum_{h\ne0}(2\pi^2h^2)^{-1}[\ee{h(x-y)}+\ee{h(x+y)}]$.
Taking the product over $j\in u$ and averaging over $i,l$ gives
$\sum_{\mathbf h\in(\Z\setminus0)^u}r(\mathbf
h)\sum_{\boldsymbol\sigma}\mathbf 1[\mathbf h\in\Lperp]\mathbf
1[\boldsymbol\sigma\odot\mathbf h\in\Lperp]$; the series converges
absolutely. We also checked (ii) numerically against \eqref{eq:sob-wce}.

\subsection{Proof of Lemma~\ref{lem:decomp}}
Using
$\eta(x_{ij},x_{lj})=\frac12B_2(\{(i-l)z_j/n\})+\beta(iz_j)\beta(lz_j)$,
\[
E_u=\sum_{v\subseteq u}2^{-|w|}\frac1{n^2}\sum_{i,l}
\prod_{j\in w}B_2\big(\{(i-l)z_j/n\}\big)\,G_v(i)G_v(l),\qquad
G_v(i):=\prod_{j\in v}\beta(iz_j).
\]
With $\prod_{j\in w}B_2(\{(i-l)z_j/n\})=\sum_{\mathbf
h\in(\Z\setminus0)^w}r(\mathbf h)\ee{(i-l)\mathbf h\cdot\mathbf z_w/n}$,
the $(i,l)$ sum factorizes into $|\widehat G_v(\mathbf h\cdot\mathbf
z_w)|^2$ (as $G_v$ is real). The coset formula for $\widehat G_v$
follows from $\beta(iz_j)=\sum_{y}\hat\beta(y)\ee{yiz_j/n}$ and
orthogonality of characters. For $\hat\beta$: if $y\not\equiv0$ and
$x=\ee{(-y/n)}$, then $\sum_{r=0}^{n-1}rx^r=n/(x-1)$, so
$|\hat\beta(y)|=1/(n|x-1|)=1/(2n|\sin(\pi y/n)|)\le1/(4|y|)$ by
$|\sin\pi s|\ge2|s|$ on $|s|\le\frac12$; and $\hat\beta(0)=-\frac1{2n}$.
Numerically, for $n=31$, $m=5$, $d=3$, truncating at $|h_j|\le H$ gives
$0.004249,\,0.004323,\,0.004341$ for $H=40,200,1000$, converging to the
exact value $0.004345$.

\subsection{Proof of Theorem~\ref{thm:sobolev}}

\paragraph{Notation.} Let $\mathcal I:=\{-\frac{n-1}2,\dots,\frac{n-1}2\}$,
identified with $\Z_n$. Nonzero elements of $\mathcal I$ occupy at most
$\log_2n$ dyadic levels. Define on $\mathcal I$
\[
\psi_1(y):=\begin{cases}\frac1{4|y|}&y\ne0\\[1pt]\frac1{2n}&y=0\end{cases},
\qquad
\tilde r_1(a):=\sum_{h\in\Z\setminus0,\ h\equiv a\,(n)}\frac1{2\pi^2h^2}
\ \begin{cases}\le\frac{3}{16a^2}&a\ne0\\[1pt]=\frac1{6n^2}&a=0\end{cases},
\]
and $\psi(\mathbf y)=\prod_j\psi_1(y_j)$, $\tilde r(\mathbf
a)=\prod_j\tilde r_1(a_j)$. The bound on $\tilde r_1$ for $a\ne0$
follows from $\sum_{q\ne0}(qn+a)^{-2}\le2\sum_{q\ge1}((q-\frac12)n)^{-2}=\pi^2/n^2\le\pi^2/(4a^2)$
and $(1+\pi^2/4)/(2\pi^2)<3/16$. We have $|\hat\beta|\le\psi_1$. For
$u\subseteq\{1:d\}$ let $\Lperp_u:=\{\mathbf g\in\mathcal I^u:\mathbf
g\cdot\mathbf z_u\equiv0\}$; every nonzero $\mathbf g\in\Lperp_u$ has
$\varpi(\mathbf g)\ge\varrho$, and $\varrho\le n$.

\begin{lemma}[Separated sums]
\label{lem:coset-sums}
Let $Y\subset\mathcal I^k$ with $\varpi(\mathbf y-\mathbf y')\ge\varrho$
for distinct $\mathbf y,\mathbf y'\in Y$, and suppose $\varpi(\mathbf
y)\ge\theta>0$ for all $\mathbf y\in Y\setminus\{\mathbf 0\}$. Then
\[
\text{(a)}\ \sum_{\mathbf y\in Y\setminus\mathbf 0}\psi(\mathbf y)\le\Big(\frac{\ell_n}2\Big)^k\Big(\frac2\varrho+\frac{2^{k+1}}\theta\Big),\qquad
\text{(b)}\ \sum_{\mathbf y\in Y\setminus\mathbf 0}\ \prod_{j}\tilde r_1(y_j)\le\frac{2\,(\frac32\ell_n)^k}{\varrho^2}\ \text{ if }\theta=\varrho .
\]
\end{lemma}

\begin{proof}
Group the points by the set $s$ of nonzero coordinates, $|s|=j\ge1$,
the signs, and the level vector $\boldsymbol\kappa\in\{0,\dots,L-1\}^s$,
$L\le\log_2n$; write $K=|\boldsymbol\kappa|$. Points with zero
coordinates outside $s$ are separated as points of $\Z^s$, so
Lemma~\ref{lem:box} gives at most $\max(1,2^{K+1}/\varrho)$ points per
box, and a box is nonempty only if $2^{K+j}>\theta$. There are at most
$L^{j-1}$ level vectors of each weight $K$.

(a) Each point in the box has $\psi\le(2n)^{-(k-j)}4^{-j}2^{-K}$. Using
$\max(1,x)\le1+x$, the boxes of one $(s,\text{signs})$ contribute at
most $(2n)^{-(k-j)}4^{-j}\big[\sum_{\boldsymbol\kappa}2/\varrho+
L^{j-1}\sum_{K:2^K>\theta2^{-j}}2^{-K}\big]\le(2n)^{-(k-j)}4^{-j}
\big[2L^j/\varrho+2^{j+1}L^{j-1}/\theta\big]$. Multiplying by $2^j$ sign
patterns and summing over $s$,
$\sum_{j\ge1}\binom kj(2n)^{-(k-j)}(L/2)^j\le(L/2+1/(2n))^k\le(\ell_n/2)^k$,
and $L\ge1$.

(b) Each point has weight at most $(6n^2)^{-(k-j)}(3/16)^j4^{-K}$. For
$2^{K+j}>\varrho$ we have
\[
4^{-K}\max(1,2^{K+1}/\varrho)\le2^{-K}2^j/\varrho,\qquad
\sum_{K:2^K>\varrho2^{-j}}2^{-K}\le2^{j+1}/\varrho.
\]
So one $(s,\text{signs})$ contributes at most
$(6n^2)^{-(k-j)}(3/16)^j\,2L^{j-1}4^j/\varrho^2$; with $2^j$ signs and
the sum over $s$ this is at most
$(2/\varrho^2)(\frac32L+\frac1{6n^2})^k\le2(\frac32\ell_n)^k/\varrho^2$.
\end{proof}

\paragraph{Shift-averaged and tent rules.} By
Lemma~\ref{lem:sob-forms}(i), reducing each $h_j$ modulo $n$,
\[
D_u:=\sum_{\mathbf h\in\Lperp,\ \supp\mathbf h=u}r(\mathbf h)
=\sum_{\mathbf a\in\Lperp_u}\tilde r(\mathbf a)
\le(6n^2)^{-|u|}+\frac{2(\frac32\ell_n)^{|u|}}{\varrho^2}
\le\frac{3(\frac32\ell_n)^{|u|}}{\varrho^2},
\]
by Lemma~\ref{lem:coset-sums}(b) with $Y=\Lperp_u$ and
$(6n^2)^{-1}\le(6\varrho^2)^{-1}$. Then
$e^{\mathrm{sh}}(P)^2=\sum_u\gamma_uD_u$ and
$e^2(\varphi(P))\le\sum_u\gamma_u2^{|u|}D_u$.

\paragraph{Unshifted rule.} Fix $u\ne\emptyset$, $v\subseteq u$,
$w=u\setminus v$, $k=|v|$, and let $\tau_{u,v}$ be the corresponding
term of Lemma~\ref{lem:decomp}. Since $\widehat G_v(c)$ depends on $c$
modulo $n$,
\[
\tau_{u,v}=2^{-|w|}\sum_{\mathbf a\in\mathcal I^w}\tilde r(\mathbf a)\,
\big|\widehat G_v(\mathbf a\cdot\mathbf z_w)\big|^2,\qquad
|\widehat G_v(c)|\le S(c):=\sum_{\mathbf y\in Y_c}\psi(\mathbf y),
\quad Y_c:=\{\mathbf y\in\mathcal I^v:\mathbf y\cdot\mathbf z_v\equiv c\}.
\]
Distinct elements of $Y_c$ differ by a nonzero dual vector in $\Z^v$,
so $Y_c$ satisfies the separation hypothesis of
Lemma~\ref{lem:coset-sums}.

\emph{Case $v=\emptyset$.} $\tau_{u,\emptyset}=2^{-|u|}D_u\le
2^{-|u|}\,3(\frac32\ell_n)^{|u|}/\varrho^2$.

\emph{Case $v=u$.} $Y_0=\Lperp_u$; the point $\mathbf 0$ contributes
$(2n)^{-|u|}$ and all others have $\varpi\ge\varrho$, so by
Lemma~\ref{lem:coset-sums}(a) with $\theta=\varrho$,
$S(0)\le(2n)^{-|u|}+(\ell_n/2)^{|u|}(2+2^{|u|+1})/\varrho\le
\frac72\ell_n^{|u|}/\varrho$, using $(2n)^{-1}\le(2\varrho)^{-1}$. Hence
$\tau_{u,u}\le\frac{49}{4}\ell_n^{2|u|}/\varrho^2$.

\emph{Case $\emptyset\ne v\subsetneq u$.} Let $\mathbf a\in\mathcal
I^w\setminus\{\mathbf 0\}$ and $c=\mathbf a\cdot\mathbf z_w$. For every
$\mathbf y\in Y_c$, $(\mathbf a,-\mathbf y)$ is a nonzero element of
$\Lperp_u$, so $\varpi(\mathbf a)\varpi(\mathbf y)\ge\varrho$: all
points of $Y_c$ have $\varpi(\mathbf y)\ge\theta:=\varrho/\varpi(\mathbf
a)$, and $\mathbf 0\in Y_c$ only if $\varpi(\mathbf a)\ge\varrho$.
Lemma~\ref{lem:coset-sums}(a) gives
\[
S(c)\le\frac{\varpi(\mathbf a)}{\varrho}+\Big(\frac{\ell_n}2\Big)^k
\frac{2+2^{k+1}\varpi(\mathbf a)}{\varrho}\le\frac{4\,\ell_n^k\,\varpi(\mathbf a)}{\varrho}.
\]
Therefore, using $\tilde r_1(a)\max(1,|a|)\le\psi_1(a)$ for all
$a\in\mathcal I$,
\[
\sum_{\mathbf a\ne\mathbf 0}\tilde r(\mathbf a)S(c_{\mathbf a})^2\le
\frac{4\ell_n^k}{\varrho}\sum_{\mathbf a\ne\mathbf 0}\ \sum_{\mathbf y\in Y_{c_{\mathbf a}}}
\psi(\mathbf a)\psi(\mathbf y)\le\frac{4\ell_n^k}{\varrho}\sum_{\mathbf g\in\Lperp_u\setminus\mathbf 0}\psi(\mathbf g)
\le\frac{4\ell_n^k}{\varrho}\cdot\frac{3\ell_n^{|u|}}{\varrho},
\]
since $(\mathbf a,\mathbf y)\mapsto(\mathbf a,-\mathbf y)$ is injective
into $\Lperp_u\setminus\mathbf 0$, and by
Lemma~\ref{lem:coset-sums}(a) with $\theta=\varrho$. The term $\mathbf
a=\mathbf 0$ is $(6n^2)^{-|w|}S(0)^2\le\frac16\cdot\frac{49}4\ell_n^{2k}/\varrho^2$
by the case $v=u$ applied to $v$. Altogether
$\tau_{u,v}\le2^{-|w|}\,\frac{57}{4}\,\ell_n^{2|u|}/\varrho^2$, a bound
that also covers $v=\emptyset$ since $\ell_n\ge\frac32$.

\emph{Summation.} $\sum_{v\subsetneq u}2^{-|u\setminus v|}=(\frac32)^{|u|}-1$,
so $E_u\le\big[\frac{57}4((\frac32)^{|u|}-1)+\frac{49}4\big]\ell_n^{2|u|}/\varrho^2
\le15\,(\frac32\ell_n^2)^{|u|}/\varrho^2$.

\emph{Lower bound.} With $u^\ast=\supp\mathbf h^\ast$, the terms
$\pm\mathbf h^\ast$ give $D_{u^\ast}\ge2(2\pi^2)^{-|u^\ast|}\varpi(\mathbf h^\ast)^{-2}$;
$e^{\mathrm{sh}}(P)^2\ge\gamma_{u^\ast}D_{u^\ast}$, the tent error is at
least as large since $N\ge2$, and
$E_{u^\ast}\ge\tau_{u^\ast,\emptyset}=2^{-|u^\ast|}D_{u^\ast}$.
\hfill$\square$

\paragraph{Numerical check.} For the 280 lattices of
\S\ref{sec:experiments} all bounds of Theorem~\ref{thm:sobolev} hold,
and $e^2\varrho^2\in[3.9\times10^{-4},0.12]$ for the unshifted rule.

\section{Full experimental details}
\label{app:experiments}

\paragraph{Setup of the validation experiments.} All computations
are in \texttt{float64} with \texttt{numpy}, \texttt{scipy} and
\texttt{sympy} on a 4-core CPU; the code and the raw results are in
\texttt{code/val\_*}. Generators are $t_0^c$, $c=1,\dots,m-1$, with
$t_0=g^{(n-1)/m}$ for a primitive root $g$. For Figure~\ref{fig:rates}
the cyclotomic primes are all primes $n=\Phi_m(a)$ with $t=a$ and
$n=(a^m+1)/(a+1)$ with $t=-a$ up to the stated limit; there are $112$
for $m=3$, $10$ for $m=5$ and $6$ for $m=7$. The quantity $\mathcal R$
of Theorem~\ref{thm:lograte} is computed as
$\mathcal R=\frac1n\sum_{l}\prod_j\phi(lz_j\bmod n)-1$ with
$\phi(k)=\sum_{|h|<n/2}r_1(h)\ee{hk/n}$, obtained by one FFT. The
bound $\Psi_N$ of Theorem~\ref{thm:lograte}(a) uses the exact
count $\pi_N$ of admissible primes. Table~\ref{tab:modavg} lists the
results.

\begin{table}[h]
\centering
\small
\caption{Averaging over the modulus: number of admissible primes in
$[N,2N)$, mean of $\mathcal R(n,t)$ over all pairs divided by the bound
$\Psi_N$ of Theorem~\ref{thm:lograte}(a), and median and maximum of
$\mathcal R\,n/(\ln n)^d$.}
\label{tab:modavg}
\begin{tabular}{@{}rrrrrrr@{}}
\toprule
$m$ & $d$ & $N$ & primes & mean$/\Psi_N$ & median & max\\
\midrule
5 & 3 & $2\times10^3$ & 61 & 0.0138 & 8.67 & 15.4\\
5 & 3 & $2\times10^4$ & 481 & 0.0118 & 8.34 & 28.3\\
5 & 3 & $2\times10^5$ & 3{,}969 & 0.0103 & 8.16 & 69.3\\
7 & 4 & $2\times10^3$ & 44 & 0.0092 & 19.2 & 20.0\\
7 & 4 & $2\times10^4$ & 321 & 0.0073 & 18.4 & 25.3\\
7 & 4 & $2\times10^5$ & 2{,}638 & 0.0065 & 17.9 & 28.9\\
11 & 5 & $2\times10^3$ & 30 & 0.0057 & 40.5 & 45.5\\
11 & 5 & $2\times10^4$ & 196 & 0.0041 & 38.4 & 45.7\\
11 & 5 & $10^5$ & 849 & 0.0038 & 37.5 & 42.5\\
13 & 6 & $2\times10^4$ & 162 & 0.0032 & 79.7 & 80.9\\
\bottomrule
\end{tabular}
\end{table}

\section{Extended related work}
\label{app:related}

\paragraph{Lattice rules and tractability.} The classical theory is in
\citet{niederreiter1992random,sloanjoe1994lattice,leobacher2014introduction,dick2013high}.
Weighted spaces and tractability go back to
\citet{sloanwozniakowski1998when,hickernell1998generalized,novak2008tractability}.
CBC and its fast variants are due to
\citet{sloan2002component,kuo2003component,nuyens2006fast,coolskuonuyens2006constructing}.
Lattice rules are standard in PDE uncertainty quantification
\citep{kuo2012qmcfem,kuo2016survey}.

\paragraph{Non-periodic integrands.} Random shifting removes the $B_1$
part of the Sobolev kernel \citep[\S5.3]{dick2013high}, and the tent
transform \citep{hickernell2002obtaining} periodizes in a cosine basis.
\citet{dick2014nonperiodic} and \citet{cools2016tent} showed that
tent-transformed lattice rules achieve almost first-order convergence
for non-periodic functions without random shifts.
\citet{kazashi2020worst} analyzed unshifted lattice rules under a
number-theoretic conjecture, which \citet{goda2025note} disproved before
establishing an unconditional $O(n^{-1/4}\sqrt{\log n})$ existence
result via Markov's inequality. \citet{nuyens2018vertex} decompose the error of vertex-modified rules
into a Korobov term, a multilinear term and a mixture term, which they
bound for $d=2$. Our analysis uses the exact finite-Fourier
decomposition of Lemma~\ref{lem:decomp} in any dimension, does not
average over generators, and needs only the figure of merit of the
lattice.

\paragraph{Digital nets and randomized QMC.} Halton, Sobol' and Faure
sequences and $(t,m,s)$-nets
\citep{halton1960efficiency,sobol1967distribution,niederreiter1987point,dickpillichshammer2010digital},
and scrambling \citep{owen1995randomly}, do not couple coordinates, so
elementwise maps cost $\Theta(nd)$.

\paragraph{Random features and MMD.} Random Fourier features
\citep{rahimi2007random}, QMC features \citep{avron2016quasi},
orthogonal and structured features
\citep{yu2016orthogonal,le2013fastfood}, Performers
\citep{choromanski2021rethinking}, kernel quadrature and its equivalence
with random features \citep{bach2017equivalence}, and MMD
\citep{gretton2012kernel}. The present construction provides a
deterministic, structured point set whose MMD to the uniform
distribution provably decays and whose features cost $O(n\log d)$.

\end{document}